\RequirePackage{fix-cm}
\documentclass[10pt,letterpaper]{article}
\ifdefined\pdfminorversion\pdfminorversion=7\fi
\usepackage[T1]{fontenc}
\usepackage{times}
\usepackage[numbers,sort&compress]{natbib}

\renewcommand{\footnoterule}{\kern-3pt\hrule width 12pc\kern2.6pt}

\makeatletter
\renewcommand{\normalsize}{\@setfontsize\normalsize{10}{11}}
\renewcommand{\small}{\@setfontsize\small{9}{10}}
\renewcommand{\footnotesize}{\@setfontsize\footnotesize{9}{10}}
\renewcommand{\scriptsize}{\@setfontsize\scriptsize{7}{8}}
\renewcommand{\tiny}{\@setfontsize\tiny{6}{7}}
\renewcommand{\large}{\@setfontsize\large{12}{14}}
\renewcommand{\Large}{\@setfontsize\Large{14}{16}}
\renewcommand{\LARGE}{\@setfontsize\LARGE{17}{20}}
\renewcommand{\huge}{\@setfontsize\huge{20}{23}}
\renewcommand{\Huge}{\@setfontsize\Huge{25}{28}}
\normalsize
\renewcommand{\section}{\@startsection{section}{1}{\z@}{-2ex plus -.5ex minus -.2ex}{1.5ex plus .3ex minus .2ex}{\large\scshape\raggedright}}
\renewcommand{\subsection}{\@startsection{subsection}{2}{\z@}{-1.8ex plus -.5ex minus -.2ex}{.8ex plus .2ex}{\normalsize\scshape\raggedright}}
\renewcommand{\subsubsection}{\@startsection{subsubsection}{3}{\z@}{-1.5ex plus -.5ex minus -.2ex}{.5ex plus .2ex}{\normalsize\scshape\raggedright}}
\renewcommand{\paragraph}{\@startsection{paragraph}{4}{\z@}{1.5ex plus .5ex minus .2ex}{-1em}{\normalsize\bfseries}}
\renewcommand{\subparagraph}{\@startsection{subparagraph}{5}{\z@}{1.5ex plus .5ex minus .2ex}{-1em}{\normalsize\scshape}}
\renewenvironment{abstract}{\par\vspace{4pt}\begingroup\fontsize{10}{12}\selectfont
  \noindent\textbf{Abstract}\par\vspace{3pt}\noindent}{\par\endgroup\vspace{6pt}}
\makeatother

\usepackage[dvipsnames]{xcolor}
\usepackage{amsmath,amssymb,graphicx,booktabs,tabularx,array,colortbl,multirow}
\usepackage{algorithm,algorithmic,placeins,microtype,tikz,enumitem,needspace}
\usepackage{tcolorbox}
\usepackage[hyphens]{url}
\usepackage[format=plain,labelformat=simple,labelsep=period,font=small]{caption}
\usepackage[font=footnotesize,skip=3pt,subrefformat=parens]{subcaption}
\usepackage[breaklinks,colorlinks,allcolors=blue,hypertexnames=false]{hyperref}
\usepackage{etoolbox}
\floatstyle{plain}\restylefloat*{algorithm}
\newcommand{\CORVA}{\textup{\textsc{Corva}}}

\newcommand{\Keep}{\textup{\textsc{Keep}}}
\newcommand{\Reroll}{\textup{\textsc{Reroll}}}
\newcommand{\Stop}{\textup{\textsc{Stop}}}
\newcommand{\PathOK}{\textup{\textsc{PathOK}}}
\newcommand{\SubmitOK}{\textup{\textsc{SubmitOK}}}
\newcommand{\SchemaOK}{\textup{\textsc{SchemaOK}}}
\newcommand{\OutOK}{\textup{\textsc{OutOK}}}
\newcolumntype{Y}{>{\raggedright\arraybackslash}X}
\newcolumntype{C}{>{\centering\arraybackslash}X}
\newcolumntype{R}{>{\raggedleft\arraybackslash}X}

\definecolor{routeblue}{HTML}{4472A8}
\newcommand{\contribnum}[1]{%
  \ifhmode\unskip\nobreak\hspace{.4em plus .12em minus .08em}\fi%
  \tikz[baseline=(n.base)]{\node[circle,fill=black,text=white,inner sep=0pt,minimum size=8.2pt,font=\sffamily\bfseries\fontsize{6}{6}\selectfont] (n) {#1};}}

\definecolor{ContentsInk}{HTML}{000000}
\makeatletter
\newif\ifappendixcontents\appendixcontentsfalse
\newcommand{\enableappendixcontents}{\appendixcontentstrue}
\newcommand{\listofappendices}{%
 \section*{Contents for Appendix}
 \begingroup\color{black}\hypersetup{linkcolor=blue}\setcounter{tocdepth}{2}
 \@starttoc{apc}\endgroup}
\let\savedaddcontentsline\addcontentsline
\renewcommand{\addcontentsline}[3]{%
 \ifappendixcontents\ifstrequal{#1}{toc}{\savedaddcontentsline{apc}{#2}{#3}}{\savedaddcontentsline{#1}{#2}{#3}}%
 \else\savedaddcontentsline{#1}{#2}{#3}\fi}
\makeatother
\definecolor{FrontMatterBlue}{HTML}{EFF5FC}
\definecolor{FrontMatterAccent}{HTML}{4525A0}
\makeatletter
\newcommand{\FrontMatterCard}{%
  \begingroup
  \noindent\hspace*{-14pt}%
  \begin{tikzpicture}
  \node[fill=FrontMatterBlue,draw=none,rounded corners=10pt,
        inner xsep=14pt,inner ysep=16pt,outer sep=0pt] {%
    \begin{minipage}{\textwidth}
    \setlength{\parindent}{0pt}\setlength{\parskip}{0pt}
    \noindent\hfill\includegraphics[width=0.32\textwidth]{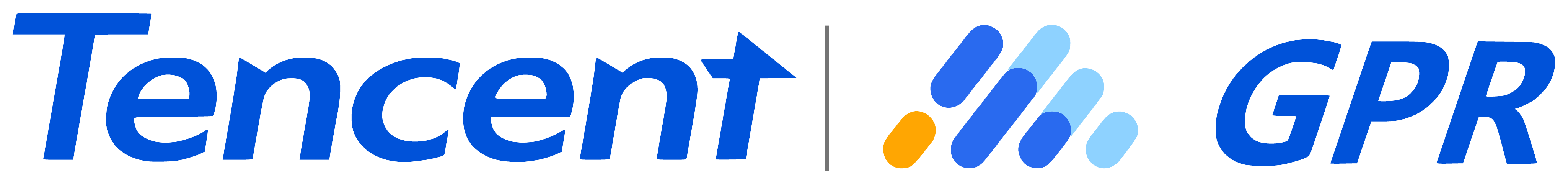}\par
    \vspace{7pt}
    {\raggedright\fontfamily{phv}\fontsize{19}{22}\selectfont\bfseries
     \@title\par}
    \vspace{10pt}
    {\raggedright\fontfamily{phv}\fontsize{10}{13}\selectfont\bfseries
     \@author\par}
    \vspace{7pt}
    {\raggedright\normalfont\fontsize{9.5}{11.5}\selectfont
     \AuthorAffiliations\par}
    \vspace{4pt}
    \begin{abstract}
Machine learning engineering agents automate model development by writing code, running experiments and refining candidate solutions. In visual tasks, this workflow must also preserve record identities, image geometry and evaluator formats as outputs pass between stages. A high validation score does not establish that exported predictions satisfy these requirements. The controller must decide whether to improve the model or repair its delivery, while retaining enough resources to execute and check the next step. We introduce \textbf{CORVA} (\textbf{C}ontract-\textbf{Or}chestrated \textbf{V}isual \textbf{A}gents), a framework that coordinates model improvement and prediction delivery around an unchanged ReAct worker. Execution and reuse contracts turn workspace diagnoses into executable stages and distinguish accepting an artifact from reusing its procedure. Budget selection compares compatible execution histories and reserves checking resources before dispatch. We evaluate image classification, object detection, semantic segmentation and visual question answering with five matched seeds per task. CORVA achieves 70.0\% quality-qualified delivery versus 50.0\% for Two-pass control, with fewer controller-output tokens and less online time. Three-pass control reaches 75.0\% but uses more of both resources. On eight additional workflow variants with five seeds each, CORVA reaches 87.5\%, compared with 67.5\% for three-pass and 35.0\% for Two-pass.
\end{abstract}
\begingroup
\fontsize{9}{11}\selectfont\setlength{\parskip}{3pt}\raggedright\urlstyle{same}
\noindent\textbf{Contact:} \href{mailto:pkushinnxu@tencent.com}{\nolinkurl{pkushinnxu@tencent.com}}, \href{mailto:neoxzhang@tencent.com}{\nolinkurl{neoxzhang@tencent.com}}\\
\textbf{Code:} \url{https://github.com/CORVA-GPR/CORVA}\par
\endgroup

    \end{minipage}};
  \end{tikzpicture}\hspace*{-14pt}\par
  \endgroup
  \vspace{2pt}}
\makeatother
\newcommand{\CaptionRoman}{\fontfamily{ptm}\selectfont\upshape\mdseries}
\DeclareCaptionFont{captionroman}{\CaptionRoman\upshape\mdseries\color{black}\hypersetup{allcolors=black}}
\renewcommand{\thesubfigure}{\Alph{subfigure}}

\title{\textcolor{FrontMatterAccent}{CORVA}: Contract-Orchestrated Visual\\Agents for Machine Learning Engineering}
\author{%
\mbox{Xin Xu\textsuperscript{1,\ensuremath{\dagger}}},
\mbox{Ke Cheng\textsuperscript{1,\ensuremath{\dagger}}},
\mbox{Yangru Huang\textsuperscript{1,\ensuremath{\dagger}}},
\mbox{Hao Wang\textsuperscript{2,\ensuremath{\dagger}}},
\mbox{Xun Liu\textsuperscript{1}},
\mbox{Qian Li\textsuperscript{1}},
\mbox{Haibin Lv\textsuperscript{1}},
\mbox{Changping Wang\textsuperscript{1}},
\mbox{Yi Li\textsuperscript{1}},
\mbox{Yuan Wang\textsuperscript{1}},
\mbox{Yue Liu\textsuperscript{1}},
\mbox{Jun Zhang\textsuperscript{1,*}},
\mbox{Jie Jiang\textsuperscript{1}}%
}
\newcommand{\AuthorAffiliations}{\textsuperscript{1}Tencent, AMS\qquad\textsuperscript{2}Xiaohongshu, China\qquad\textsuperscript{\ensuremath{\dagger}}Equal contribution.\qquad\textsuperscript{*}Corresponding author.}
\hypersetup{
  pdftitle={CORVA: Contract-Orchestrated Visual Agents for Machine Learning Engineering},
  pdfauthor={Xin Xu, Ke Cheng, Yangru Huang, Hao Wang, Xun Liu, Qian Li, Haibin Lv, Changping Wang, Yi Li, Yuan Wang, Yue Liu, Jun Zhang, Jie Jiang},
  pdfsubject={Machine Learning Engineering, Visual Agents, Agent Orchestration}
}
\begin{document}
\raggedbottom
\FrontMatterCard
\setlength{\parskip}{4pt}
\setlength{\abovedisplayskip}{6pt plus 1pt minus 2pt}
\setlength{\belowdisplayskip}{6pt plus 1pt minus 2pt}
\section{Introduction}
\label{sec:introduction}\label{sec:intro}

Completing a visual machine learning task requires more than a high validation score. Inputs must remain aligned, code must run, and exported predictions must satisfy the evaluator. Language agents automate this work through tool interaction and executable code~\cite{react,toolformer,codeact,sweagent}. Machine learning engineering (MLE) agents search and refine programs~\cite{aide,rdagent,mlestar}, extending automation across model development and deployment~\cite{automlagent,mlzero}. Benchmarks assess these workflows in software and MLE~\cite{swebench,mlagentbench,mlebench,mledojo} and broader interactive environments~\cite{agentbench,visualagentbench}. Each stage raises a choice: improve the model, investigate a failure, or finish the export.

In visual tasks, intermediate outputs complicate this choice. Visual programming composes perception tools~\cite{visprog,vipergpt,mmreact,hugginggpt}, while search, sketching and generated functions extend visual reasoning~\cite{vstar,visualsketchpad,vadar}. Passing outputs onward requires tracking record identities and geometry. Consider a detector whose boxes remain in resized-image coordinates but are exported as original-image coordinates. More training or a new frame declaration leaves the coordinate error untouched. Repair requires the recorded transformation. Figure~\ref{fig:contracts} illustrates related failures on public images. These failures concern delivery; even a correctly exported prediction can miss the required quality threshold.

\begingroup
\begin{figure}[!htbp]
\centering
\captionsetup[subfigure]{font=small,labelfont=normalfont,textfont=normalfont,justification=centering,singlelinecheck=false,margin=0pt,skip=3pt}
\begin{subfigure}[t]{0.318\textwidth}
\centering
\includegraphics[width=\linewidth]{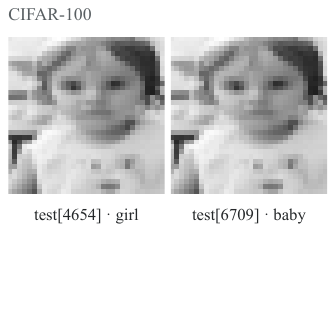}
\caption{Same pixels, different records}
\label{fig:contracts-identity}
\end{subfigure}\hfill
\begin{subfigure}[t]{0.338\textwidth}
\centering
\includegraphics[width=\linewidth]{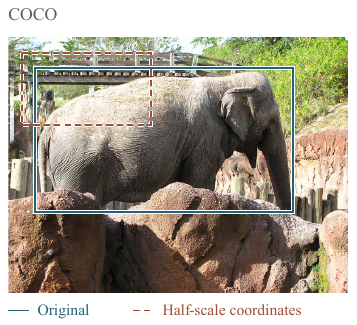}
\caption{Wrong coordinate frame}
\label{fig:contracts-frame}
\end{subfigure}\hfill
\begin{subfigure}[t]{0.318\textwidth}
\centering
\includegraphics[width=\linewidth]{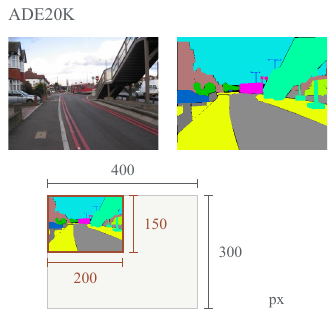}
\caption{Wrong mask size}
\label{fig:contracts-shape}
\end{subfigure}
\caption{Delivery constraints on public images. (A) Two CIFAR-100 records have identical pixels and filenames but different published labels; pixels and filenames cannot uniquely identify a record. (B) Half-scale COCO coordinates remain in bounds but use the wrong frame. (C) A $150\times200$ ADE20K mask violates the required $300\times400$ shape ($H\times W$); gray marks the required extent.}
\label{fig:contracts}
\end{figure}
\endgroup

\enlargethispage{1\baselineskip}Existing methods help organize these decisions. Feedback and search revise attempted solutions~\cite{selfrefine,reflexion,tot,lats}; workflow states and specialized roles organize execution~\cite{stateflow,autogen,metagpt}. Planning structures subgoals and separates reasoning from observations~\cite{deps,rewoo}, while skill and workflow memories supply reusable procedures~\cite{voyager,agentworkflowmemory}. A selected procedure can run only with the required workspace inputs. For the detector, even a correct diagnosis cannot produce an executable repair without the transformation record.

Verification and contracts already constrain implementation, execution and evaluation~\cite{automlagent,contragent,leeroo}. The handoff depends on what each check establishes. A format check may accept the detector's export even though its coordinates remain wrong. Mistaking this for repair success can propagate the defect or preserve a faulty procedure. Further attempts also consume the limited resources needed to check the eventual result.

\textbf{The problem is to turn available evidence into executable work that can be completed and checked within the remaining budget.} This presents three linked challenges.
(1) The controller must distinguish model-quality gaps from delivery failures. Validation scores, logs and artifact checks describe different aspects of progress; their sources and missing information determine what they establish.
(2) A diagnosis must become an executable intervention with a testable outcome. This requires available inputs and permissions, followed by separate decisions about accepting the artifact and reusing the procedure.
(3) Resource allocation must cover failures and checking. Past outcomes and costs may not transfer across tasks or executable revisions, yet the controller must select affordable work and decide when to stop.

\textbf{Contributions.} We introduce \CORVA{}, a framework for coordinating model improvement and delivery in visual MLE.
\contribnum{1}~\textbf{Orchestrating model improvement and delivery.} \CORVA{} uses workspace evidence to distinguish model-quality gaps from delivery failures and determine the next stage of work. Evidence, Action and Budget connect diagnosis, stage construction and selection through validated handoffs around an unchanged ReAct worker.
\contribnum{2}~\textbf{Contracts for execution and reuse.} We check required inputs and permissions before dispatch, then distinguish artifact acceptance from Profile promotion. A failed stage may still yield an acceptable artifact; promotion additionally requires successful execution and satisfaction of the output contract.
\contribnum{3}~\textbf{Budgeting execution and checking together.} We select stages using outcomes and costs from compatible executions of the same revision. The controller reserves checking resources before dispatch, charges unsuccessful attempts, and stops when no eligible stage remains.

The evaluation measures quality-qualified delivery and examines stage ablations, experience reuse and resource allocation (Section~\ref{sec:experiments}).

\section{Preliminaries and Related Work}
\label{sec:preliminaries}\label{sec:related}

\subsection{Agent Orchestration}
Agent orchestration selects operations and their inputs from an interaction history $\mathcal H_t=(o_0,a_0,\ldots,a_{t-1},o_t)$:
\begin{equation}
a_t\sim\pi(\cdot\mid\mathcal H_t),\qquad
o_{t+1}\sim\mathcal T(\cdot\mid\mathcal H_t,a_t),
\label{eq:agent-interaction}
\end{equation}
where $\pi$ selects action $a_t$; execution returns observation $o_{t+1}$ through $\mathcal T$ and extends the history. ReAct interleaves reasoning and tool use~\cite{react}; ReWOO separates planning from observations, and StateFlow organizes explicit transitions~\cite{rewoo,stateflow}. Contracts constrain actions and outcomes: ContrAgent checks temporal requirements, while KAPSO specifies evaluation and stopping rules~\cite{contragent,leeroo}. \CORVA{} selects bounded stages for a ReAct worker.

\subsection{Visual MLE Agents}
Visual MLE agents develop models and artifacts for vision tasks~\cite{mlebench}. For artifact $y$, let
\begin{equation}
\begin{aligned}
Q_{\rm val}(y)&=\operatorname{Metric}(y;\mathcal D_{\rm val}),\\
C(y)&=\bigwedge_{j=1}^{m}\chi_j(y),
\end{aligned}
\label{eq:visual-mle}
\end{equation}
where the task-native metric on validation data $\mathcal D_{\rm val}$ is defined for evaluable outputs and oriented so that larger is better. Boolean checks $\chi_j$ cover applicable record, frame, mask-shape and format requirements. Section~\ref{sec:method-setting} uses $Q_{\rm val}$ and $C$ to separate quality improvement from artifact repair. Official scoreability is determined separately; test results remain outside online decisions. Appendix~\ref{app:related-work} extends the comparisons.

\section{Method}
\label{sec:method}

\begin{figure}[!htbp]
\centering
\renewcommand{\thesubfigure}{\Alph{subfigure}}
\includegraphics[width=\linewidth]{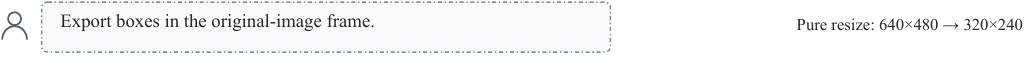}\\[-1pt]
\begin{subfigure}[t]{0.3333\linewidth}
\centering
\includegraphics[width=\linewidth]{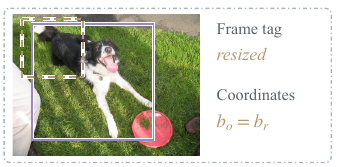}
\caption{Keep export}\label{fig:motivation-case-a}
\end{subfigure}%
\begin{subfigure}[t]{0.3333\linewidth}
\centering
\includegraphics[width=\linewidth]{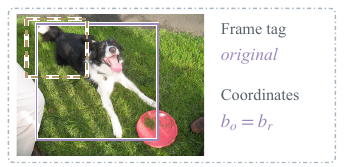}
\caption{Relabel only}\label{fig:motivation-case-b}
\end{subfigure}%
\begin{subfigure}[t]{0.3333\linewidth}
\centering
\includegraphics[width=\linewidth]{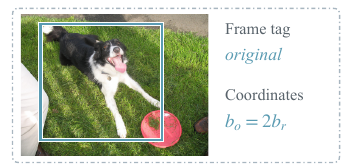}
\caption{Inverse mapping}\label{fig:motivation-case-c}
\end{subfigure}
\begin{subfigure}[t]{\linewidth}
\centering
\includegraphics[width=\linewidth]{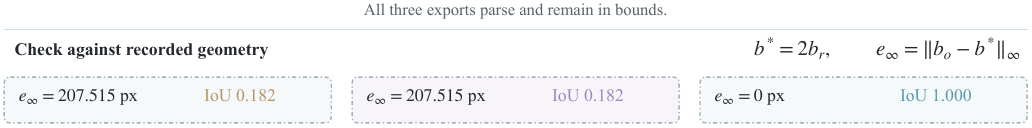}
\caption{Geometric consequence of each export}\label{fig:motivation-case-d}
\end{subfigure}
\caption{\textbf{Relabeling leaves the geometric error unchanged.}
(A,B) Relabeling changes the frame tag but leaves the half-scale coordinates unchanged.
(C) Inverse mapping restores the original-image geometry.
(D) Maximum coordinate residual $e_\infty$ (pixels) and reference IoU.
Here $b_o$ and $b_r$ are exported and resized $xywh$ boxes.
IoU measures recovery of that geometry. Purple denotes the reference.}
\label{fig:motivation-case}

\end{figure}

\begin{figure}[!htbp]
\centering
\includegraphics[width=\textwidth]{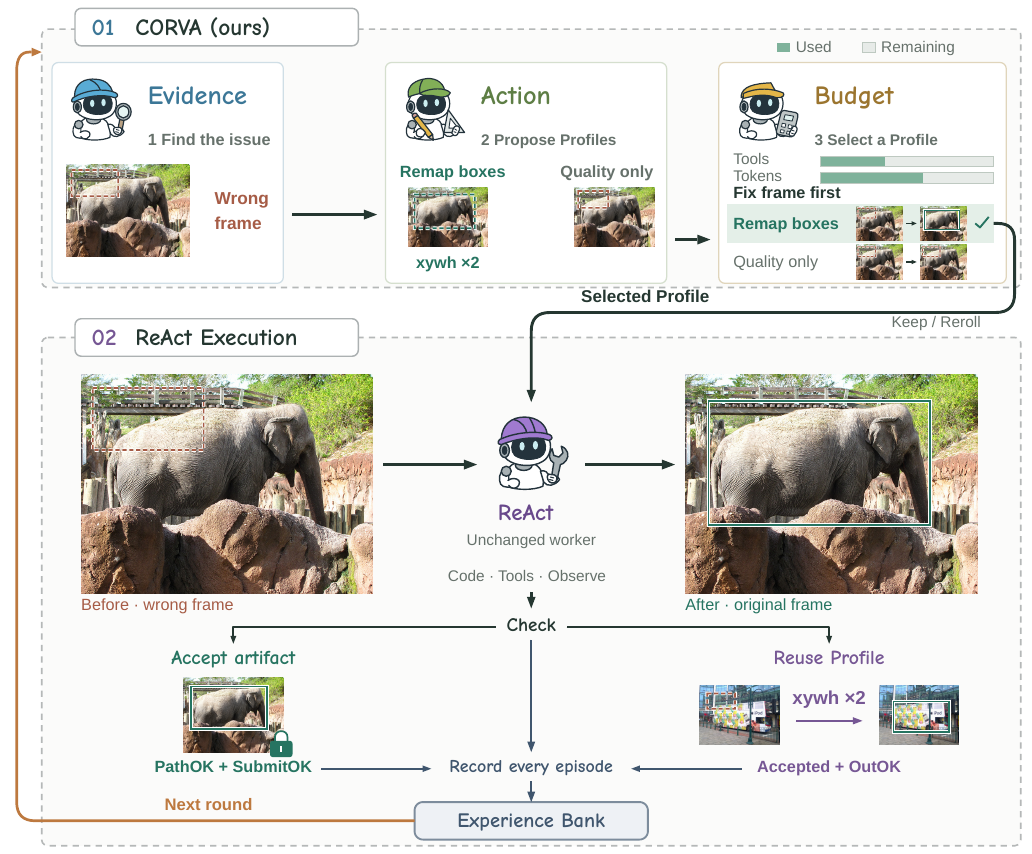}
\caption{\CORVA{} (ours) control loop. Within 01, Evidence compiles observations, Action proposes Profiles, and Budget selects one in sequence. Within 02, ReAct executes it; checks admit artifacts after \PathOK{} and \SubmitOK{}, while Profile reuse also requires \OutOK{} (success and the output contract). The Writer records every episode. If continuing, refreshed workspace evidence and role-specific Bank views inform the next controller round. Stop skips execution. Bars show used and remaining budgets. Both candidates fit after checker reservation; remapping takes priority while the frame mismatch remains. The bus illustrates the same coordinate repair on a different image.}
\label{fig:architecture}
\end{figure}

\subsection{Motivation}
\label{sec:motivation}
Accurate stage selection is central to completing visual MLE tasks under limited resources. A validation score alone cannot determine whether to improve the model, repair an export, or finish the task.

Selecting the next stage is non-trivial due to two challenges. \contribnum{1}~\textbf{A diagnosis must support an executable repair.} A parseable export can still violate image geometry; correcting it requires the recorded transformation. \contribnum{2}~\textbf{Repair must leave resources for checking.} Execution, failed attempts and verification draw from the same finite budget.

\textbf{Case study.} Figure~\ref{fig:motivation-case} compares exports under a known half-scale resize. Retaining coordinates (A) or only relabeling their frame (B) leaves both exports parseable and in bounds, yet misplaced by a maximum coordinate residual of $207.515$ pixels. Inverse mapping (C) reduces it to zero. This repair requires the recorded transform and resources to execute and check it; geometric correctness alone does not establish predictive quality.

\subsection{The CORVA Framework}
\label{sec:method-setting}
In this section, we define the controller roles (Figure~\ref{fig:architecture}). Evidence and Action call the model; Budget selects deterministically. The manifest fixes permitted tools, shared controller/worker tool and generated-token caps and delivery predicates $C(y)$; native validation defines $Q_{\rm val}$. The round state $(w_t,\mathbf b_t,\mathcal M_t,\mathcal P_t,\mathcal R_t)$ comprises workspace, budget, experience bank, Profile library and accepted versions, initially $\mathcal R_0=\varnothing$. Each role reads a compatible bank view; only Writer appends records or promotes Profiles (Appendix~\ref{app:method-retrieval}). Continuing refreshes evidence and bank records.

\paragraph{Evidence Agent.}
\label{sec:method-perceive}
Evidence reads versioned workspace observations and read-only history to identify delivery and quality gaps:
\begin{equation}
\begin{aligned}
E_t&=(\Omega_t,\mathcal G_t,\mathbf b_t,\Pi_t),\\
\mathcal G_t&=\mathcal G_t^{\rm deliv}\cup\mathcal G_t^{\rm qual},
\end{aligned}
\label{eq:evidence}
\end{equation}
where $\Omega_t$ records artifact and validation state, and $\Pi_t$ records sources. Delivery gaps include export prerequisites; quality gaps target validation improvement. Fields distinguish observed, derived and unavailable values. \SchemaOK{} validates types, references and derivations before handoff. Unavailable values cannot satisfy required inputs; invalid cards terminate through metered settlement (Appendix~\ref{app:method-controller-procedures}).

\paragraph{Action Agent.}
\label{sec:method-construct}
Action uses validated Evidence, the Profile library and bank view $\mathcal M_t^{\rm act}$ to group gaps by outcome, respect prerequisites, and retrieve compatible Profiles or propose provisional ones:
\begin{equation}
\mathcal A_t=\operatorname{Action}(E_t,\mathcal P_t;\mathcal M_t^{\rm act}),
\label{eq:action}
\end{equation}
where each candidate $a=(g,p)$ targets one distinct outcome group $g$; the complete array passes contract validation (Section~\ref{sec:method-contracts}) before Budget.

\paragraph{Budget Agent.}
\label{sec:method-select}
Given validated candidates, the post-controller balance and revision-matched records, Budget forms the eligible set $\mathcal F_t\subseteq\mathcal A_t$ and outputs a Decision Card:
\begin{equation}
\begin{aligned}
a_t&=\begin{cases}
\operatorname*{arg\,min}\limits_{a\in\mathcal F_t}^{\rm lex}\kappa_t(a),&\mathcal F_t\ne\varnothing,\\
\bot,&\mathcal F_t=\varnothing,
\end{cases}\\
\kappa_t(a)&=(\tau_a,-\widetilde\Delta_a,\widehat c_a^{\rm tool},
\widehat c_a^{\rm tok},u_a,\operatorname{id}(a)).
\end{aligned}
\label{eq:selection}
\end{equation}
The card retains exclusion reasons; Section~\ref{sec:method-budget} details selection.

In the coordinate example, Evidence records the frame mismatch and the available resize transform, so Action can specify the remapping step and its required inputs. Budget compares that candidate with a quality-improvement candidate after reserving the cost of checking the export.

\subsection{ReAct Execution}
\label{sec:method-contracts}\label{sec:method-execution}\label{sec:method-budget}
In this section, we describe admission, budget allocation and settlement around the unchanged ReAct worker.

\paragraph{Before execution.}
Profiles specify identifiers, applicability, executable entries, inputs, permissions and output checks. Deterministic validation rejects missing required inputs, permission expansion, unregistered predicates and duplicate functional signatures. Valid arrays, including empty ones, reach Budget; invalid arrays terminate without filtering (Appendix~\ref{app:method-controller-procedures}).

Budget eligibility in Equation~\ref{eq:selection} requires valid contracts and affordable execution with bounded checks. The controller reserves the checking allowance before dispatch. Estimates use compatible same-revision executions; ordinary empirical eligibility requires positive target utility and failure rate below one (cold-start, bounded recovery and utility/cost definitions: Appendix~\ref{app:method-selection}). Ranking prioritizes active delivery gaps or prerequisites ($\tau_a=0$, otherwise tier one), then target utility, lower tool/token cost and scarcity $u_a=1/(n_a+1)$, with canonical ID breaking ties. An empty eligible set gives \Stop{}; an unchanged target/signature gives \Keep{}; a different pair, including initially, gives \Reroll{}.

\paragraph{Execution and settlement.}
For $a_t=(g_t,p_t)\ne\bot$, ReAct executes $p_t$ in $w_t$ with allowance $\boldsymbol\ell_t$ and checker reserve $\mathbf q_t$:
{\small
\begin{equation}
(w_{t+1},y_t,s_t,\mathbf c_t^{\rm exec})
=\operatorname{ExecuteAndCheck}(p_t,w_t;\boldsymbol\ell_t,\mathbf q_t),
\label{eq:stage-interface}
\end{equation}
}
where $y_t$, $s_t$ and $\mathbf c_t^{\rm exec}$ are the attempted artifact, terminal status and actual execution/checking cost. Costs, including failures, are charged once to the shared allowance (Appendix~\ref{app:method-accounting}). Writer accepts identified current-round artifacts passing \PathOK{} and \SubmitOK{} ($C(y)=1$) as immutable packages. Profile promotion also requires \OutOK{}: successful completion and the output contract. A failed stage may thus leave an accepted artifact.

Writer atomically records every episode, including failure and \Stop{}. \Stop{} executes nothing and changes neither trusted set. Termination returns the validation-best accepted output or no submission; test results remain offline. Internal acceptance does not establish official evaluator validity (admission and return rules: Appendix~\ref{app:formal-admission}).

\newcommand{\CORVAResultTable}{%
\begin{table}[!htbp]
\centering
\caption{Main results. (A,C) Five-seed mean $\pm$ SD and pooled counts. (B) Held-out test quality on Valid outputs, with scoreable $n$ superscripts. Bold/underline: best/second-best means, including ties. $^{\S}$Study-defined controls share a ReAct worker. Q/V/E: Qualified/Valid/Ever-Valid; denominators 20 (A), 25 (C). Three-pass Ever-Valid/FVB include the corrected S04 acceptance; other event summaries retain the original records. $^{*}$Includes 100\% no-event penalties. Exact paired McNemar $p$ (\CORVA{} (ours)--Two-pass): Q .2891, V/E .2500; event $p$ unreported. Native cohorts differ; tests/records: Appendices~\ref{app:eval-statistics} and~\ref{app:rq1}. $^{\dagger}$independent reimplementation; $^{\ddagger}$adaptation. Valid uses original logs. See Appendix~\ref{app:rq1} for the subsequent audit and Table~\ref{tab:additional-native-quality} for validation scores.}
\label{tab:headline}
\begingroup
\normalfont\color{black}\small
\fontsize{8.4}{10.3}\selectfont\setlength{\tabcolsep}{2.3pt}
\renewcommand{\arraystretch}{1.09}
\setlength{\aboverulesep}{0.8pt}
\setlength{\belowrulesep}{1.0pt}
\colorlet{headlinefill}{routeblue!9}
\captionsetup[subtable]{position=top,font=small,skip=2pt}
\begin{subtable}[t]{\linewidth}
\centering
\caption{Core delivery and budget to event (\%; 20 launches/controller)}
\label{tab:headline-delivery}\label{tab:headline-timing}
\setlength{\tabcolsep}{1.9pt}\medmuskip=1.6mu
\begin{tabularx}{\linewidth}{@{}lCCCCCr@{}}
\toprule
Controller & Qualified $\uparrow$ & Valid $\uparrow$ & Ever-Valid $\uparrow$ & FVB $\downarrow$ & FQB $\downarrow$ & Q/V/E \\
\midrule
One-pass~\cite{react}$^{\S}$ & $20.00\pm32.60$ & $\mathbf{85.00}\pm33.54$ & $\underline{90.00}\pm22.36$ & $55.84\pm15.38^{*}$ & $65.10\pm13.13^{*}$ & 4/17/18 \\
Two-pass~\cite{react}$^{\S}$ & $50.00\pm17.68$ & $70.00\pm32.60$ & $80.00\pm20.92$ & $67.18\pm13.18^{*}$ & $74.85\pm10.37^{*}$ & 10/14/16 \\
Three-pass~\cite{react}$^{\S}$ & $\mathbf{75.00}\pm30.62$ & $\mathbf{85.00}\pm22.36$ & $\mathbf{95.00}\pm11.18$ & $\underline{54.10}\pm12.05^{*}$ & $\underline{62.98}\pm12.91^{*}$ & 15/17/19 \\
ReWOO~\cite{rewoo}$^{\ddagger}$ & $55.00\pm11.18$ & $70.00\pm20.92$ & $80.00\pm20.92$ & $63.10\pm7.67^{*}$ & $71.88\pm7.89^{*}$ & 11/14/16 \\
LATS~\cite{lats}$^{\ddagger}$ & $65.00\pm37.91$ & $\underline{80.00}\pm20.92$ & $85.00\pm22.36$ & $59.04\pm8.11^{*}$ & $67.18\pm8.37^{*}$ & 13/16/17 \\
Repair-first~\cite{react}$^{\S}$ & $30.00\pm11.18$ & $45.00\pm20.92$ & $55.00\pm20.92$ & $82.60\pm14.42^{*}$ & $88.48\pm12.13^{*}$ & 6/9/11 \\
\rowcolor{headlinefill}
\CORVA{} (ours) & $\underline{70.00}\pm20.92$ & $\mathbf{85.00}\pm22.36$ & $\mathbf{95.00}\pm11.18$ & $\mathbf{44.58}\pm12.94^{*}$ & $\mathbf{51.43}\pm11.99^{*}$ & 14/17/19 \\
\bottomrule
\end{tabularx}
\end{subtable}
\par\vspace{3pt}
\begin{subtable}[t]{\linewidth}
\centering
\caption{Core test quality ($\uparrow$; Valid outputs)}
\label{tab:headline-native}
\begin{tabularx}{\linewidth}{@{}Y>{\centering\arraybackslash}X>{\columncolor{headlinefill}\centering\arraybackslash}X@{}}
\toprule
Task / metric & Two-pass~\cite{react}$^{\S}$ & \CORVA{} (ours) \\
\midrule
CIFAR-100 / Top-1 (\%) & $\underline{80.22}\pm1.54^{[5]}$ & $\mathbf{81.40}\pm0.71^{[5]}$ \\
VQAv2 / Acc. (\%) & $\underline{60.95}\pm2.04^{[4]}$ & $\mathbf{61.68}\pm1.90^{[5]}$ \\
ADE20K / mIoU & $\underline{39.57}\pm2.66^{[3]}$ & $\mathbf{40.43}\pm2.21^{[4]}$ \\
COCO / box mAP & $\underline{34.30}\pm2.69^{[2]}$ & $\mathbf{35.50}\pm2.61^{[3]}$ \\
\bottomrule
\end{tabularx}
\end{subtable}\par\vspace{3pt}
\begin{subtable}[t]{\linewidth}
\centering
\caption{External delivery (\%; 25 launches/system)}
\label{tab:headline-external}
\setlength{\tabcolsep}{2.5pt}
\begin{tabularx}{\linewidth}{@{}YCCC@{}}
\toprule
System & Qualified $\uparrow$ & Valid $\uparrow$ & Pooled Q/V \\
\midrule
MLE-STAR~\cite{mlestar}$^{\dagger}$ & $40.00\pm37.42$ & $68.00\pm30.33$ & 10/17 \\
AIDE~\cite{aide} & $28.00\pm41.47$ & $56.00\pm40.99$ & 7/14 \\
MLEvolve~\cite{mlevolve} & $\underline{48.00}\pm46.04$ & $\underline{76.00}\pm21.91$ & 12/19 \\
\rowcolor{headlinefill}
\CORVA{} (ours) & $\mathbf{64.00}\pm40.99$ & $\mathbf{88.00}\pm17.89$ & 16/22 \\
\bottomrule
\end{tabularx}
\end{subtable}
\endgroup
\end{table}
}

\newcommand{\CORVAControllerFigure}{%
\begin{figure}[!htbp]
\centering
\input{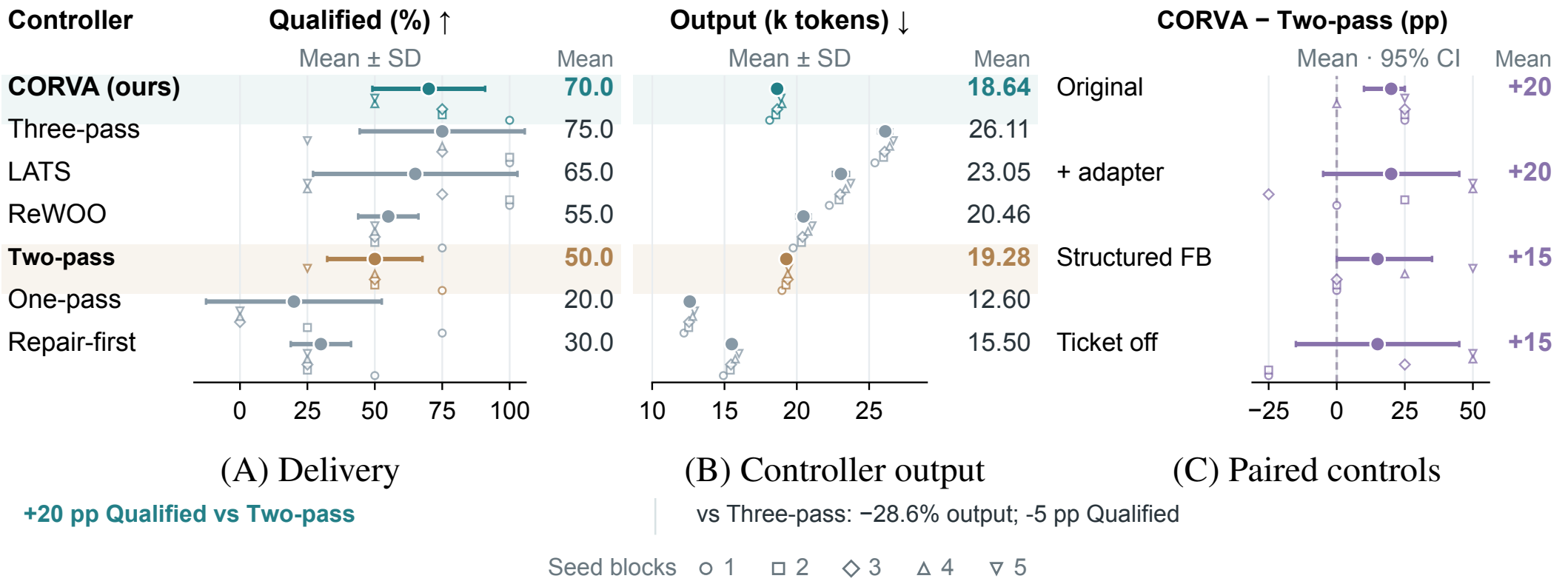}
\caption{Delivery and controller output. (A,B) Core comparisons; output excludes Worker generations. (C) \CORVA{} minus Two-pass Qualified differences: original; shared export adapter; predicate/source feedback only for Two-pass; recovery tickets disabled in both. Hollow symbols: five seed blocks averaging four tasks. Filled points/intervals: mean $\pm$ SD (A,B); mean and 95\% bootstrap CI (C).}
\label{fig:controller_tradeoffs}
\end{figure}
}

\newcommand{\CORVAAblationFigure}{%
\begin{figure}[!htbp]
\centering
\input{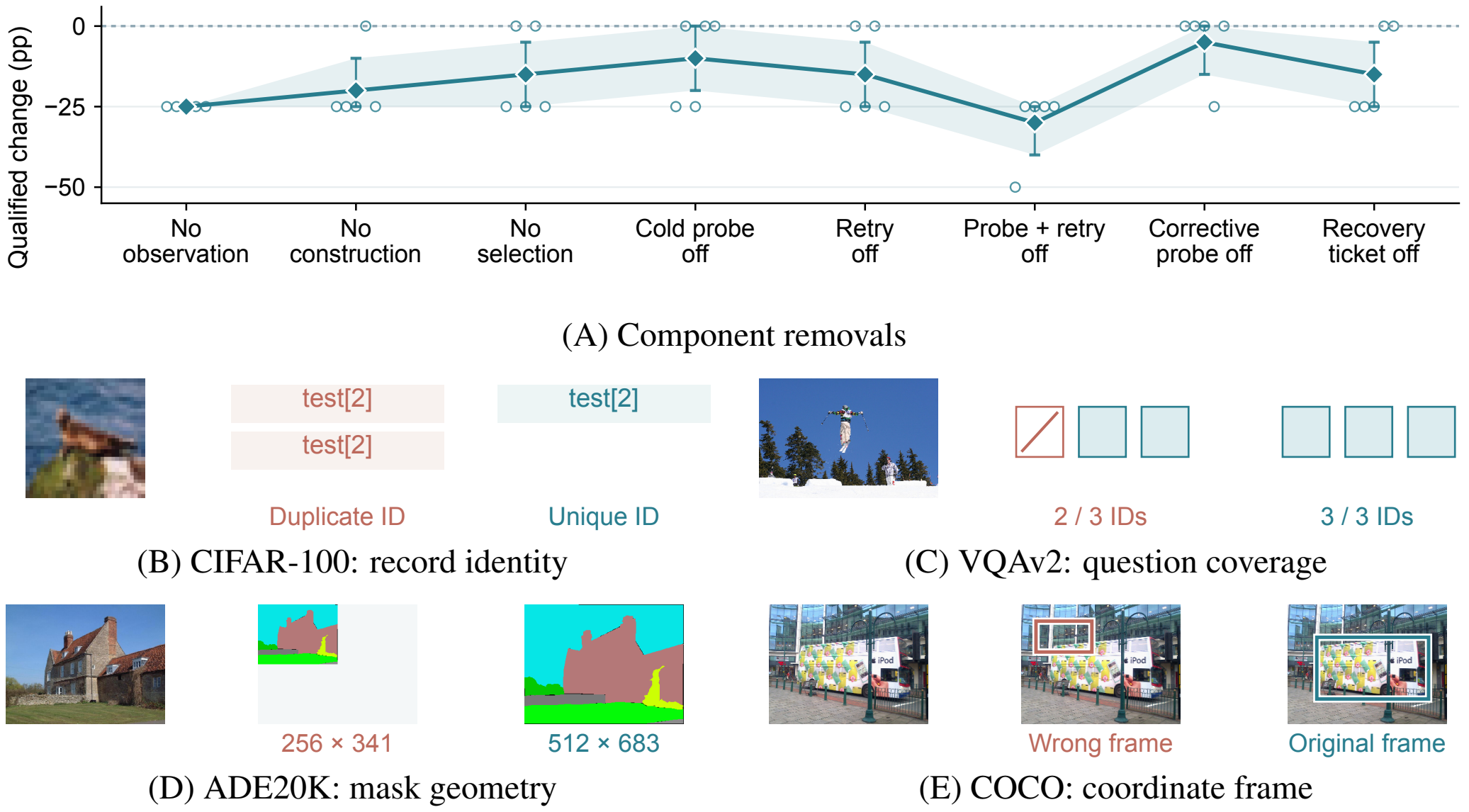}
\caption{Component ablations and contract checks. (A) Five paired seed-block Qualified differences, their means and 95\% bootstrap CIs. (B--E) The examples show duplicate IDs, missing questions, mask-size errors and coordinate-frame mismatches. Mask dimensions are height $\times$ width. Appendix~\ref{app:rq2} reports diagnostic counts. Figure~\ref{fig:executed-checks} gives eight more cases with sample IDs.}
\label{fig:mechanism_diagnostics}
\end{figure}
}

\newcommand{\CORVAExperienceFigure}{%
\begin{figure}[!htbp]
\centering
\input{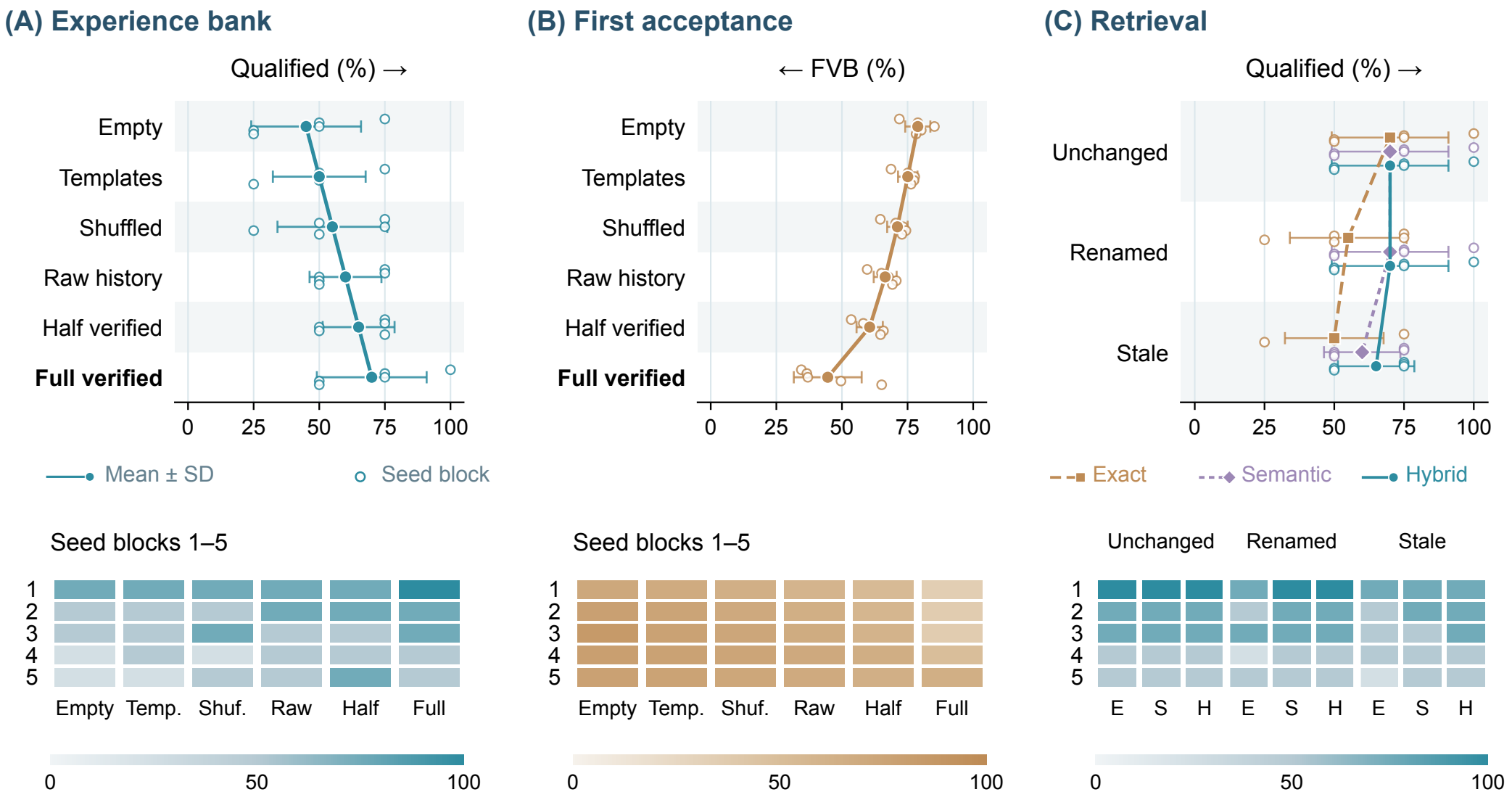}
\caption{Experience and retrieval. Open markers: five seed blocks of four tasks; filled markers and error bars: mean $\pm$ SD. Heatmaps retain the same seed-block values. FVB includes 100\% no-event penalties. (C) Simulated retrieval replay. Figure~\ref{fig:bank-retrieval}(B) reports FVB. Table~\ref{tab:retrieval-diagnostics} reports coverage, stale selections and FQB.}
\label{fig:experience_transfer}
\end{figure}
}

\newcommand{\CORVAResourcesFigure}{%
\begin{figure}[!htbp]
\centering
\input{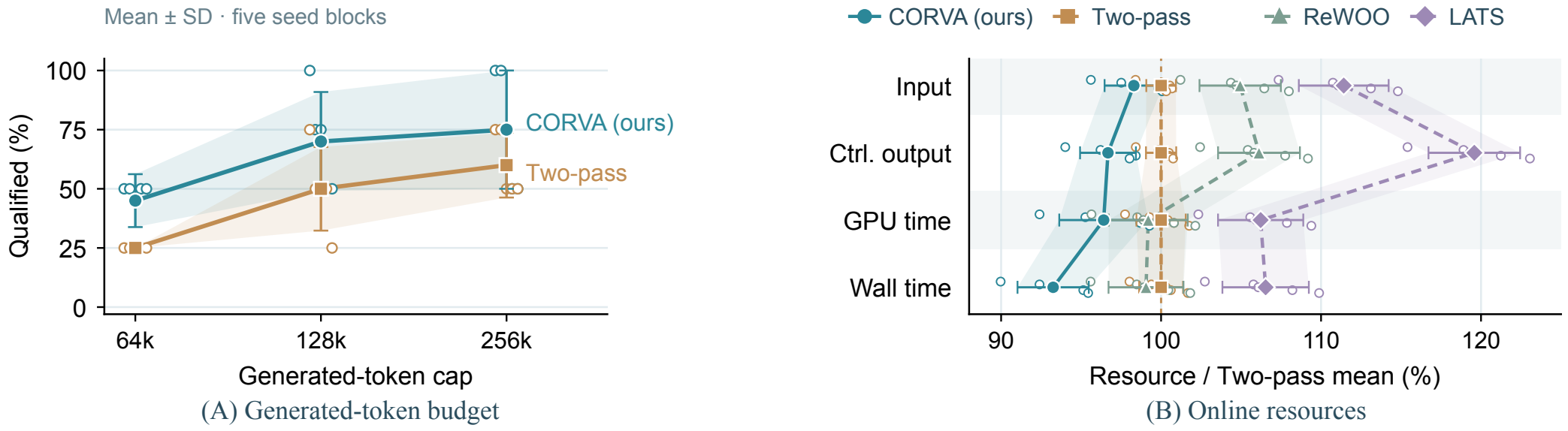}
\caption{Resource use and budget sensitivity. (A) Qualified delivery under generated-token caps. (B) Input tokens, controller-output tokens, GPU time, and wall time, normalized by the Two-pass overall mean (100\%). Open points show five task-averaged seed blocks; filled markers, bars, and bands show mean $\pm$ SD. Lines in (B) guide comparisons across resource metrics.}
\label{fig:resource_tradeoffs}
\end{figure}
}

\clearpage
\section{Experimental Results}
\label{sec:experiments}

We evaluate overall performance, staged control and component contributions, experience reuse, and resource use through four research questions (RQs):
\begin{enumerate}[label={},leftmargin=0pt,itemsep=1pt,topsep=2pt,parsep=0pt]
\item \textbf{RQ1:} \emph{Does the full framework improve delivery and native quality?} (Section~\ref{sec:overall})
\item \textbf{RQ2:} \emph{How do staged control and individual components affect delivery?} (Section~\ref{sec:robustness})
\item \textbf{RQ3:} \emph{How do bank content and retrieval affect experience reuse?} (Section~\ref{sec:transfer})
\item \textbf{RQ4:} \emph{How much does the framework cost, and how does budget affect delivery?} (Section~\ref{sec:resources})
\end{enumerate}
\CORVAResultTable

\subsection{Evaluation Setup}
\label{sec:setup}

\noindent\textbf{Datasets.} We conduct our core evaluation on CIFAR-100\footnote{\url{https://www.cs.toronto.edu/~kriz/cifar.html}}, COCO\footnote{\url{https://github.com/cocodataset/cocoapi}}, ADE20K\footnote{\url{https://github.com/CSAILVision/ADE20K}} and VQAv2\footnote{\url{https://github.com/GT-Vision-Lab/VQA}}~\cite{cifar100,coco,ade20k,vqav2}. We use five matched seeds per task (20 launches/controller). A separate batch adds two workflow variants per task (40 launches/controller; Appendix~\ref{app:rq1}). Five MLE-bench Lite\footnote{\url{https://github.com/openai/mle-bench}} classification competitions add five matched seeds each (25 launches/system). Core launches start without accepted artifacts or injected defects; test labels remain outside the workspace (Appendix~\ref{app:eval-visual}).

\noindent\textbf{Baselines.} We benchmark \CORVA{} against six core controls and three external MLE systems. The core controls comprise Two-pass, One-pass, Three-pass, Repair-first, and adaptations of ReWOO~\cite{rewoo} and LATS~\cite{lats}. Our main control, Two-pass, jointly drafts and revises Evidence and Action in two model calls per outer decision, matching \CORVA{}'s two-call design and retaining deterministic Budget. One-pass and Three-pass vary the call count. Study-defined Repair-first follows a fixed repair/retry order; \CORVA{} ranks eligible, contract-conditioned candidates using compatible historical utility and cost. Core comparisons share the worker, information access, schemas, permissions and resource caps; ReWOO and LATS charge all branches and replans (Appendix~\ref{app:rq2}). On five MLE-bench Lite classification tasks, we compare three external systems: our MLE-STAR reproduction~\cite{mlestar}, AIDE~\cite{aide} and MLEvolve~\cite{mlevolve} (Appendix~\ref{app:rq1}).

\begin{figure}[!htbp]
\centering
\input{figures/selected03_delivery}
\caption{Delivery and controller output. (A,B) Core comparisons; output excludes Worker generations. (C) \CORVA{} minus Two-pass Qualified differences: original; shared export adapter; predicate/source feedback only for Two-pass; recovery tickets disabled in both. Hollow symbols: five seed blocks averaging four tasks. Filled points/intervals: mean $\pm$ SD (A,B); mean and 95\% bootstrap CI (C).}
\label{fig:controller_tradeoffs}
\end{figure}

\noindent\textbf{Evaluation Metrics.} We employ three delivery metrics across $n$ launches. Here $N_V$ counts final artifacts passing the fixed delivery checks (Valid finals or Valid outputs), $N_Q$ counts those also meeting the offline test threshold, and $N_E$ counts launches with any internally accepted artifact:
\begin{equation}
\begin{aligned}
\mathrm{Qualified}&=100N_Q/n,\\
\mathrm{Valid}&=100N_V/n,\\
\mathrm{Ever\text{-}Valid}&=100N_E/n,
\end{aligned}
\label{eq:eval-delivery}
\end{equation}
where Q/V/E abbreviate Qualified/Valid/Ever-Valid. Pooled Q/V/E in Table~\ref{tab:headline} reports the raw counts $N_Q$, $N_V$ and $N_E$ summed over all tasks and seeds, in that order; Pooled Q/V omits $N_E$. The percentage columns report five-seed mean $\pm$ SD. Failed or absent finals count as neither Valid nor Qualified. Native quality uses scoreable Valid finals, with sample sizes reported; unavailable scores are N/A.

For semantic segmentation on ADE20K, \emph{mIoU} (mean intersection-over-union) averages class-wise pixel intersection divided by union, using partition-wide counts over classes with ground-truth support and ignoring label 0. For object detection on COCO, \emph{box mAP} is bounding-box mean average precision over classes and IoU thresholds $0.50{:}0.05{:}0.95$. Both use a 0--100 scale. Core thresholds are 78.0\% Top-1, 33.0 box mAP, 38.0 mIoU and 59.0\% VQA accuracy; minimization reverses the inequality.

For cumulative generated tokens $g_i(t)$ and cap $B_i$, let $t_i^g$ and $t_i^q$ mark first internal acceptance and the first admitted, validation-selected, scoreable incumbent meeting the offline test threshold, respectively. Then
\begin{equation}
\mathrm{FVB}_i=100\frac{g_i(t_i^g)}{B_i},\qquad
\mathrm{FQB}_i=100\frac{g_i(t_i^q)}{B_i}.
\label{eq:eval-events}
\end{equation}
Missing events receive 100\% (lower is better). Test scores are retrospective on sealed incumbents; online selection uses validation alone. Five seed-block values $x_s$ give mean $\pm$ SD:
\begin{equation}
\bar x=\frac{1}{5}\sum_{s=1}^{5}x_s,\qquad
s_x=\sqrt{\frac{1}{4}\sum_{s=1}^{5}(x_s-\bar x)^2}.
\label{eq:eval-seed-summary}
\end{equation}
Delivery blocks average four core tasks, eight workflow variants or five external tasks. Native paired effects first average shared-scoreable instance differences within each seed. Paired effects are $d_s=x_s^{\rm C}-x_s^{\rm J}$; pooled rates are $100\sum_s a_s/\sum_s b_s$ for success/launch counts $a_s,b_s$. For method $m$ and resource $r$, normalized use is $100\bar r_m/\bar r_{\rm Joint}$; resources include input and controller-output tokens, GPU time and online wall time. Tests and accounting: Appendices~\ref{app:eval-statistics},~\ref{app:rq2} and~\ref{app:a28}.

\noindent\textbf{Implementation Details.} We run paired controllers using \texttt{gpt-4o-2024-11-20}\footnote{\url{https://developers.openai.com/api/docs/models/gpt-4o}} with matched decoding, tools and initial workspaces. The default allowance is 128k generated tokens and 500 tool calls, charging controller/worker generations, failures and retries; stage execution uses one H20-96GB. Full runtime, memory and prompt settings are in Table~\ref{tab:method-config} and Appendix~\ref{app:method-prompts}.

\subsection{Overall Performance (RQ1)}
\label{sec:overall}
In this section, we compare overall performance under shared resource limits.
\contribnum{1}~\textbf{Delivery and timing.} \CORVA{} returns 14/20 Qualified artifacts versus 15/20 for three-pass and 10/20 for Two-pass (Table~\ref{tab:headline}). The original logs give 17/20 versus 14/20 Valid finals. A later audit finds 20/20 for both (Appendix~\ref{app:rq1}). The 20 pp gap over Two-pass is descriptive (exact paired McNemar $p=0.2891$). \CORVA{} uses 28.6\% fewer controller-output tokens at 5 pp lower Qualified than three-pass (Figure~\ref{fig:controller_tradeoffs}(A,B)). It has the lowest core FVB/FQB, 22.60/23.42 pp below Two-pass under the same 100\% no-event penalty.
\contribnum{2}~\textbf{Workflow variants.} On eight additional variants, \CORVA{} returns 35/40 Qualified artifacts, versus 27/40 for three-pass and 14/40 for Two-pass: observed differences of 20.0 and 52.5 pp. The delivery advantage over Two-pass therefore extends to the added initial configurations (Appendix~\ref{app:rq1}).
\contribnum{3}~\textbf{Native quality.} Core matched runs with scoreable Valid outputs from both controllers provide 2--5 pairs/task; no exact Wilcoxon $p<0.05$. In the added variants, these matched comparisons favor \CORVA{} on all four native metrics, with seed-averaged paired gains over Two-pass of $1.55\pm0.24$ pp Top-1, $1.57\pm0.04$ mAP, $1.59\pm0.04$ mIoU and $1.54\pm0.11$ pp VQA accuracy (7/6/7/6 pairs, all five seeds).
\contribnum{4}~\textbf{Additional tasks.} On five MLE-bench Lite~\cite{mlebench} competitions and five seeds, Qualified is $64.0\pm41.0\%$ (16/25), versus $40.0\pm37.4\%$ (10/25) for our MLE-STAR reproduction. \CORVA{} has the highest Qualified and Valid rates among these four systems; native cohorts and variation appear in Table~\ref{tab:additional-native-quality} and Appendix~\ref{app:rq1}.

\begin{figure}[!htbp]
\centering
\input{figures/selected03_ablation}
\caption{Component ablations and contract checks. (A) Five paired seed-block Qualified differences, their means and 95\% bootstrap CIs. (B--E) The examples show duplicate IDs, missing questions, mask-size errors and coordinate-frame mismatches. Mask dimensions are height $\times$ width. Appendix~\ref{app:rq2} reports diagnostic counts. Figure~\ref{fig:executed-checks} gives eight more cases with sample IDs.}
\label{fig:mechanism_diagnostics}
\end{figure}

\subsection{Staged Control and Component Ablations (RQ2)}
\label{sec:robustness}\label{sec:ablation}
We examine staged control and component contributions through matched controls and ablations.
\contribnum{1}~\textbf{Staged control.} The mean Qualified gap over Two-pass remains 20 pp with a shared export adapter and is 15 pp with structured predicate/source feedback added only to Two-pass (Figure~\ref{fig:controller_tradeoffs}(C)). Both modified-control intervals include zero.
\contribnum{2}~\textbf{Component ablations.} Figure~\ref{fig:mechanism_diagnostics}(A) shows changes from the full controller's 70\% Qualified rate. Figure~\ref{fig:components}(A) shows absolute rates. NoObservation forwards raw observations and checker logs without Evidence compilation, reducing Qualified to 45\%. Strict diagnosis hit rate is $88.0\pm2.0\%$ versus $72.0\pm2.0\%$ for the Two-pass control across five diagnostic state-set repetitions (Appendix~\ref{app:rq2}). NoConstruct removes grouping and contract-conditioned proposal instructions while retaining schemas, validation and budgets; Qualified falls to 50\%. This tests stage construction with validators held fixed. NoSelect replaces deterministic selection with a paid model choosing valid candidates; Qualified falls to 55\%. This tests the rule together with its charged overhead. Selected repairs succeed in 8/10 \CORVA{} cases versus 4/8 Two-pass cases, conditional on different controller trajectories. Appendix~\ref{app:rq2} reports first-blocker results and separate audits of artifact acceptance and Profile promotion. Figure~\ref{fig:mechanism_diagnostics}(B--E) illustrates record, coverage, shape and frame violations through controlled examples (Figure~\ref{fig:executed-checks}).
\contribnum{3}~\textbf{Recovery mechanisms.} Disabling cold-start probing and same-entry retry reduces Qualified to 40\%. With recovery tickets disabled, Two-pass/staged Qualified is 40/55\% but Valid is 75/70\% (Appendix~\ref{app:rq2}, Figure~\ref{fig:components}(B)). Under ticket removal, the two metrics rank the controllers differently; the 15 pp Qualified gap has a 95\% bootstrap CI of $[-15,45]$ pp (Figure~\ref{fig:controller_tradeoffs}(C)).

\FloatBarrier
\subsection{Experience Reuse and Retrieval (RQ3)}
\label{sec:transfer}
\begin{figure}[!htbp]
\centering
\input{figures/selected03_experience}
\caption{Experience and retrieval. Open markers: five seed blocks of four tasks; filled markers and error bars: mean $\pm$ SD. Heatmaps retain the same seed-block values. FVB includes 100\% no-event penalties. (C) Simulated retrieval replay. Figure~\ref{fig:bank-retrieval}(B) reports FVB. Table~\ref{tab:retrieval-diagnostics} reports coverage, stale selections and FQB.}
\label{fig:experience_transfer}
\end{figure}

In this section, we test experience content and retrieval, holding compatibility and promotion checks fixed.
\contribnum{1}~\textbf{Bank content.} Qualified rises from 45\% with empty memory to 70\% with the full bank (Figure~\ref{fig:experience_transfer}(A); Appendix~\ref{app:eval-memory}).
\contribnum{2}~\textbf{First acceptance.} Full-bank FVB is $21.89\pm10.59$ pp lower than with raw history (five-seed paired mean $\pm$ SD; Figure~\ref{fig:experience_transfer}(B)). No-event penalties are retained.
\contribnum{3}~\textbf{Simulated retrieval replay.} Exact/semantic/hybrid retrieval yield 70/70/70\% Qualified unchanged, 55/70/70\% after renaming and 50/60/65\% with stale records (Figure~\ref{fig:experience_transfer}(C)).
\contribnum{4}~\textbf{Online retrieval.} Separate online runs test the two perturbed settings only: Hybrid achieves $45.0\pm37.1\%$ (9/20) after renaming and $40.0\pm37.9\%$ (8/20) with stale records, versus 0/20 for Exact in each. Hybrid delivers qualifying outputs in both tested settings where Exact delivers none (Appendix~\ref{app:rq3}).

\subsection{Resource Use and Budget Sensitivity (RQ4)}
\label{sec:resources}
\begin{figure}[!htbp]
\centering
\input{figures/selected03_resources}
\caption{Resource use and budget sensitivity. (A) Qualified delivery under generated-token caps. (B) Input tokens, controller-output tokens, GPU time, and wall time, normalized by the Two-pass overall mean (100\%). Open points show five task-averaged seed blocks; filled markers, bars, and bands show mean $\pm$ SD. Lines in (B) guide comparisons across resource metrics.}
\label{fig:resource_tradeoffs}
\end{figure}

In this section, we test whether delivery gains persist across budget limits and measure resource use.
\contribnum{1}~\textbf{Budget sensitivity.} Five-seed Qualified gaps over Two-pass are $20.00\pm11.18$/$20.00\pm11.18$/$15.00\pm13.69$ pp at 64k/128k/256k full-pipeline generated-token caps (Figure~\ref{fig:resource_tradeoffs}(A)). The mean delivery advantage remains positive at every tested cap. The cap includes controller and Worker generations. Both controllers use the same Worker, so the comparison concerns how they allocate the shared allowance. Input and simulated-cost sweeps show the same direction (Figure~\ref{fig:budget-sweeps}, with paired SDs in Appendix~\ref{app:rq4}). These comparisons cover the tested task families: COCO and VQAv2 share image sources, and the workflow variants span few independent source problems.
\contribnum{2}~\textbf{Resource use.} Compared with Two-pass, \CORVA{} uses 18.64k versus 19.28k controller-output tokens and 15.34 versus 16.45 hours of online wall time. Figure~\ref{fig:controller_tradeoffs}(B) reports output tokens and Figure~\ref{fig:resource_tradeoffs}(B) shows resource use relative to Two-pass. Its higher Qualified delivery thus comes with lower controller output and online runtime in this suite. Three-pass reaches 75\% Qualified versus \CORVA{}'s 70\%, but uses 26.11k output tokens and 17.21 hours: the higher delivery rate comes at greater cost in this comparison. Controller-output tokens cover all branches and replans, excluding Worker generations; online time excludes offline evaluation (Appendix~\ref{app:a28}).
\par

\FloatBarrier
\section{Conclusion}
\label{sec:conclusion}\label{sec:discussion}
In this work, we introduce \CORVA{} to coordinate model improvement and prediction delivery in visual MLE. Execution and reuse contracts connect diagnoses to executable stages and separate artifact acceptance from procedure reuse. Budget selection reserves resources for output checks.

\noindent Across classification, detection, segmentation and visual question answering, \CORVA{} improves overall Qualified delivery over Two-pass with fewer controller-output tokens and less online time. It also exceeds three-pass control in Qualified delivery on eight additional workflow variants. On these variants, it also improves all four native metrics over Two-pass in matched runs where both return scoreable outputs.

\clearpage
\FloatBarrier
{\small
\bibliographystyle{ieeenat_fullname}
\bibliography{main,supplement_datasets}
}
\clearpage
\appendix
\setcounter{figure}{0}\setcounter{table}{0}\setcounter{algorithm}{0}
\renewcommand{\thefigure}{S\arabic{figure}}
\renewcommand{\thetable}{S\arabic{table}}
\renewcommand{\thealgorithm}{S\arabic{algorithm}}
\renewcommand{\theHfigure}{supp.\arabic{figure}}
\renewcommand{\theHtable}{supp.\arabic{table}}
\enableappendixcontents\listofappendices
\clearpage
\section{Extended Related Work}
\label{app:related-work}

\subsection{Agent Orchestration}
ReAct couples reasoning with interaction, and Toolformer learns tool use~\cite{react,toolformer}. CodeAct and SWE-agent study executable actions and software interfaces~\cite{codeact,sweagent}. Self-Refine revises generated solutions; Tree of Thoughts and LATS explore reasoning paths~\cite{selfrefine,tot,lats}. ReWOO separates reasoning from worker observations~\cite{rewoo}, while DEPS separates description, explanation, planning and subgoal selection~\cite{deps}. StateFlow uses process states~\cite{stateflow}; CAMEL, AutoGen and MetaGPT organize specialized roles~\cite{camel,autogen,metagpt}. ContrAgent compiles temporal requirements into automata for online gating and offline trace checks~\cite{contragent}. Ahn and Kim encode source, routing, output and trace constraints in an executable harness~\cite{harnesscontracts}. KAPSO's evaluator contracts govern measurement, comparison and stopping, with budget and feasibility constraints, experiment histories and best-artifact return~\cite{leeroo}. For reusable experience, Reflexion retains verbal feedback~\cite{reflexion}, and Voyager learns executable skills through environmental feedback and self-verification~\cite{voyager}. Experiential Co-Learning and Agent Workflow Memory extract shortcuts and routines from trajectories~\cite{experientialcolearning,agentworkflowmemory}; KAPSO learns from successful and failed optimization traces~\cite{leeroo}.

\subsection{Visual MLE Agents}
SWE-bench, MLE-bench and MLE-Dojo supply software and machine learning engineering tasks and environments~\cite{swebench,mlebench,mledojo}. AIDE searches code, and R\&D-Agent iterates hypotheses and implementation~\cite{aide,rdagent}. AIRA studies search and exploration~\cite{aira}. MLEvolve combines graph search with retrospective memory, while ML-Master accumulates experience over long runs~\cite{mlevolve,mlmaster}. MLE-STAR combines model search and targeted refinement with debugging and data-use checks~\cite{mlestar}. VisProg, ViperGPT, MM-ReAct and HuggingGPT compose vision models and code~\cite{visprog,vipergpt,mmreact,hugginggpt}.

\section{Reproduction Details}
\label{app:implementation}\label{app:method-details}
In this section, we describe the datasets and implementation settings used in our study.

\subsection{Dataset Descriptions}
\label{app:eval-visual}\label{app:evaluator-records}
In this section, we list the datasets by evaluation setting. The four core tasks use five matched seeds each (20 launches per controller). Their workspaces start without accepted artifacts or injected defects, and held-out labels remain outside controller inputs.

\noindent\textbf{Core visual tasks.}
\begin{itemize}[leftmargin=*,itemsep=3pt,topsep=3pt,parsep=0pt]
\item \textbf{CIFAR-100}~\cite{cifar100}\footnote{\url{https://www.cs.toronto.edu/~kriz/cifar.html}}: Image classification with 40,000 training, 10,000 internal-validation and 10,000 official-test images. Predictions retain split/row identities and class IDs 0--99. We measure Top-1 accuracy, with a qualification threshold of $78.0\%$.
\item \textbf{COCO}~\cite{coco}\footnote{\url{https://github.com/cocodataset/cocoapi}}: Object detection using random halves of val2017: 2,500 online-validation and 2,500 held-out images. Exports retain image/category IDs and original-image coordinates. Box AP averages IoU thresholds .50:.05:.95 over all object sizes, with at most 100 detections; the qualification threshold is $33.0$.
\item \textbf{ADE20K}~\cite{ade20k}\footnote{\url{https://github.com/CSAILVision/sceneparsing}}: Semantic segmentation using 1,000 online-validation and 1,000 held-out images from the official validation set. Masks preserve image dimensions and class encoding. We ignore ground-truth label 0, accumulate a partition-wide confusion matrix and average IoU over classes with positive ground-truth support. All 150 classes occur in the held-out partition; the qualification threshold is $38.0$ mIoU.
\item \textbf{VQAv2}~\cite{vqav2}\footnote{\url{https://github.com/GT-Vision-Lab/VQA}}: Visual question answering using random question-wise halves of val2014. Question IDs are disjoint, although images can overlap. Exports cover all required questions and preserve question/image alignment. The native scorer applies answer normalization and soft accuracy; the qualification threshold is $59.0\%$.
\end{itemize}
Core thresholds were fixed before target runs. The scoring commands are \texttt{eval/run\_cifar.py}, \texttt{run\_coco.py}, \texttt{run\_ade.py} and \texttt{run\_vqa.py}; coverage and delivery checks are distinct from native scoring. COCO image coverage and VQA question-ID alignment are checked before native scoring.

\noindent\textbf{MLE-bench Lite}~\cite{mlebench}\footnote{\url{https://github.com/openai/mle-bench}}. The external visual suite uses the following five competitions, each with five matched seeds (25 launches per system). Native metrics and inclusive study thresholds are listed below; results appear in Appendix~\ref{app:rq1}.
\begin{itemize}[leftmargin=*,itemsep=3pt,topsep=3pt,parsep=0pt]
\item \textbf{Aerial Cactus Identification}~\cite{aerialcactus2019}\footnote{\href{https://github.com/openai/mle-bench/tree/main/mlebench/competitions/aerial-cactus-identification}{\nolinkurl{aerial-cactus-identification}}}: Binary classification of cactus presence in aerial images; AUC $\ge0.90$.
\item \textbf{SIIM--ISIC Melanoma Classification}~\cite{siimisic2020}\footnote{\href{https://github.com/openai/mle-bench/tree/main/mlebench/competitions/siim-isic-melanoma-classification}{\nolinkurl{siim-isic-melanoma-classification}}}: Melanoma classification from skin-lesion images; AUC $\ge0.80$.
\item \textbf{Plant Pathology}~\cite{thapa2020plantpathology}\footnote{\href{https://github.com/openai/mle-bench/tree/main/mlebench/competitions/plant-pathology-2020-fgvc7}{\nolinkurl{plant-pathology-2020-fgvc7}}}: Classification of apple-leaf conditions; mean AUC $\ge0.85$.
\item \textbf{Dog Breed Identification}~\cite{cukierski2017dogbreed}\footnote{\href{https://github.com/openai/mle-bench/tree/main/mlebench/competitions/dog-breed-identification}{\nolinkurl{dog-breed-identification}}}: Dog-breed classification; log loss $\le1.50$.
\item \textbf{APTOS 2019}~\cite{aptos2019}\footnote{\href{https://github.com/openai/mle-bench/tree/main/mlebench/competitions/aptos2019-blindness-detection}{\nolinkurl{aptos2019-blindness-detection}}}: Diabetic-retinopathy grading from retinal images; weighted $\kappa\ge0.75$.
\end{itemize}
AUC measures class discrimination as the area under the receiver operating characteristic curve; mean AUC averages the per-class values. Log loss penalizes low predicted probability for the true class. Weighted $\kappa$ measures chance-corrected agreement between predicted and true grades, with quadratic weights for grade differences. Higher AUC and weighted $\kappa$, and lower log loss, indicate better predictions.

\subsection{Implementation Details}
\label{app:method-manifest}\label{app:method-schema}\label{app:method-prompts}\label{app:method-retrieval}
\label{app:runtime-rules}\label{app:method-assessment}\label{app:method-accounting}\label{app:accepted-packages}\label{app:formal-admission}\label{app:eval-statistics}\label{app:multiseed}\label{app:reporting}
In this section, we detail the controller implementation and the runtime and evaluation settings used in our experiments.
\begin{figure}[!htbp]
\centering
\begingroup
\tcbset{corvaprompt/.style={
  colback=black!3,colframe=black!55,colbacktitle=black!72,
  coltitle=white,boxrule=.4pt,arc=2pt,
  left=5pt,right=5pt,top=5pt,bottom=5pt,
  fontupper=\small\rmfamily\raggedright,fonttitle=\small\rmfamily\bfseries,
  equal height group=corvaroles,
  before skip=0pt,after skip=0pt}}
\begin{subfigure}[t]{.323\textwidth}
\vspace{0pt}
\begin{tcolorbox}[corvaprompt,title={Evidence}]
\textbf{Input.} Manifest, workspace observations, checker events, validation records and Evidence memory.
\par\smallskip
\textbf{Operation.} Identify delivery and quality gaps. Attach typed values, status and source references; mark unsupported fields unavailable.
\par\smallskip
\textbf{Output.} One validated \texttt{Evidence} object, or a typed failure.
\end{tcolorbox}
\caption{Evidence role}\label{fig:role-evidence}
\end{subfigure}\hfill
\begin{subfigure}[t]{.323\textwidth}
\vspace{0pt}
\begin{tcolorbox}[corvaprompt,title={Action}]
\textbf{Input.} Validated Evidence, manifest, Profile library and Action memory.
\par\smallskip
\textbf{Operation.} Propose at most one Profile per target group, respecting prerequisites, registered predicates and tool permissions.
\par\smallskip
\textbf{Output.} A validated \texttt{Candidate} array, or a typed failure. New Profiles remain provisional.
\end{tcolorbox}
\caption{Action role}\label{fig:role-action}
\end{subfigure}\hfill
\begin{subfigure}[t]{.323\textwidth}
\vspace{0pt}
\begin{tcolorbox}[corvaprompt,title={Budget}]
\textbf{Input.} Evidence, validated candidates, budget, execution history, prior action, manifest and ledger.
\par\smallskip
\textbf{Operation.} Check eligibility and reserved checking cost; rank eligible candidates deterministically.
\par\smallskip
\textbf{Output.} A \texttt{Decision} card: \Keep, \Reroll{} or \Stop, with assessments and reasons. No model call.
\end{tcolorbox}
\caption{Budget role}\label{fig:role-budget}
\end{subfigure}
\endgroup
\caption{The three controller interfaces. (A,B) Summaries of the prompted roles; (C) deterministic Budget selection. \textbf{Handoff.} Evidence $\rightarrow$ Action $\rightarrow$ Budget $\rightarrow$ ReAct execution and checks. All roles use declared inputs; unavailable required inputs block dispatch, and hidden test information is excluded. Appendix~\ref{app:method-prompts} summarizes the interfaces and Appendix~\ref{app:algorithms} gives the algorithms.}
\label{fig:role-prompts}
\end{figure}

\noindent\textbf{Runtime Settings.}
Table~\ref{tab:method-config} summarizes the model, decoding, resource and semantic/hybrid retrieval settings. CORVA does not train its controller; dispatched stages may train task models. The manifest fixes splits, evaluator versions, tools, permissions and predicates. Paired launches restore the same initial workspace and declared memory.

\begin{table}[!htbp]
\centering\footnotesize\setlength{\tabcolsep}{3pt}
\caption{Controller and execution settings. Stage allowances aggregate calls; checking uses a reserved part of that allowance. Here $\cos$ denotes embedding cosine similarity in the semantic/hybrid retrieval controls.}
\label{tab:method-config}\label{tab:method-config-policy}\label{tab:method-config-runtime}
\begin{tabularx}{\linewidth}{@{}p{.38\linewidth}Y@{}}
\toprule
Setting & Value \\
\midrule
Model & \href{https://developers.openai.com/api/docs/models/gpt-4o}{\texttt{gpt-4o-2024-11-20}} \\
Decoding & Temperature $0.2$; top\_p $0.95$ \\
Rounds / context & $20$ / $128$k tokens \\
Run allowance & $500$ tool calls; $128$k generated tokens \\
Stage allowance & $100$ calls; $32$k tokens \\
Checker reserve & $8$ calls; $2$k tokens \\
Timeouts & $2$ h/stage; $48$ h/run \\
Hardware & $1\times$H20-96GB \\
Retrieval controls & \href{https://developers.openai.com/api/docs/models/text-embedding-3-large}{\texttt{text-embedding-3-large}}; top-$8$; $\cos\ge0.75$ \\
\bottomrule
\end{tabularx}
\end{table}

\noindent\textbf{Controller Implementation.}
\emph{Evidence and Action} compile observations and construct candidate Profiles, respectively. Each makes at most one generation attempt per round using the interfaces in Figure~\ref{fig:role-prompts}; malformed or incomplete outputs fail validation. Exact retrieval returns all compatible episodes. It supplies observations to Evidence and contracts and outcomes to Action. Hidden test information is excluded. Context overflow fails the input check. Budget uses the complete matched execution history.

Evidence fields carry a typed value, an observed/derived/unavailable status and source references; derived values also name a registered rule and its inputs. Candidates bind target gaps to Profiles and, for recovery, a failed-episode reference. Decisions record selection, eligibility and rejection reasons. Schema checks reject unknown keys, invalid enums, nonfinite values and unresolved references. Prompts restrict both roles to the supplied inputs and treat workspace and memory contents as data.

\emph{Budget} selects deterministically from execution history matched by key, revision, metric, partition and executor. For $n>0$ matched executions, the empirical estimates are
\begin{equation}
\begin{gathered}
\widehat\Delta_d=n^{-1}\sum_jg_j^d,\quad
\widehat\Delta_q=n^{-1}\sum_jg_j^q,\\
\widehat r=n^{-1}\sum_jf_j,\quad
\widehat{\mathbf c}=\left\lceil n^{-1}\sum_j\mathbf c_j\right\rceil,
\end{gathered}
\label{eq:assessments}
\end{equation}
where $j=1,\ldots,n$ indexes the $n$ matched executions. Superscripts $d$ and $q$ denote delivery and quality: $g_j^d$ is one if execution $j$ resolves its delivery group or prerequisite, and zero otherwise; $g_j^q$ is its after-minus-before validation-score change on the same partition and metric, oriented so positive means improvement. The indicator $f_j$ is one for execution or stage-outcome failure and zero otherwise. The vector $\mathbf c_j$ counts tool calls and generated tokens used by execution, restoration and checks. Thus, $\widehat\Delta_d$, $\widehat\Delta_q$ and $\widehat r$ estimate resolution rate, mean validation change and failure rate. The ceiling $\lceil\cdot\rceil$ rounds each mean-cost component upward to an integer to obtain $\widehat{\mathbf c}$.
Failures remain in the averages; unmeasured quality deltas contribute zero scheduling utility but remain null in records. Ordinary eligibility requires positive target utility and $\widehat r<1$; unmeasured revisions use the stage allowance as estimated cost. Each untried key permits one cold probe. Each launch/key has one shared recovery ticket, consumed at dispatch even on failure. The ticket permits a same-revision tool-error retry without contract/permission violations or an attested correction to an untried revision without permission violation. Checking resources are reserved before dispatch; unused allowance is released afterward. Appendix~\ref{app:algorithms} gives the selection procedure.

\emph{Writer} debits actual controller and execution costs, including failed or interrupted work, exactly once. Neither Budget nor Writer generates tokens:
\begin{equation}
\begin{gathered}
\mathbf c_t^{\rm ctrl}=\mathbf c_t^{\rm ev}+\mathbf c_t^{\rm act},\quad
\mathbf c_t^{\rm bud}=\mathbf0,\\
\mathbf b'_t=\mathbf b_t-\mathbf c_t^{\rm ctrl},\quad
\mathbf b_{t+1}=\mathbf b'_t-\mathbf c_t^{\rm exec},
\end{gathered}
\label{eq:budget}
\end{equation}
where $t$ indexes controller rounds and all cost and budget vectors contain tool-call and generated-token counts. Superscripts $\mathrm{ev}$, $\mathrm{act}$, $\mathrm{bud}$ and $\mathrm{ctrl}$ denote Evidence, Action, Budget and total controller use; $\mathbf c_t^{\rm exec}$ covers worker execution, restoration and checks. The balances $\mathbf b_t$, $\mathbf b'_t$ and $\mathbf b_{t+1}$ are measured before controller calls, after those calls and after execution settlement, respectively. The zero vector $\mathbf0$ means no Budget model or environment calls; computation time is recorded separately.
Durable attempt IDs and receipts prevent duplicate dispatch or debit on resume; missing receipts suspend further calls. Writer updates the accepted artifacts and reusable Profiles as
\begin{equation}
\begin{gathered}
\mathcal R_{t+1}=\mathcal R_t\cup\{y_t\mid L_t=1\},\\
\mathcal P_{t+1}=\mathcal P_t\cup\{p_t\mid L_tO_t=1\},
\end{gathered}
\label{eq:admission}
\end{equation}
where $\mathcal R_t$ and $\mathcal P_t$ are the accepted-artifact set and reusable Profile library before round $t$. The attempted artifact is $y_t$, and $p_t$ is the executed Profile. The indicator $L_t$ is one only for a current-execution artifact passing \PathOK{} (required delivery dependencies) and \SubmitOK{} (the task's submission contract). The indicator $O_t=\OutOK(s_t,p_t,w_{t+1})$ requires successful terminal status $s_t$ and satisfaction of $p_t$'s output predicates in the resulting workspace $w_{t+1}$. The conditional unions add $y_t$ when $L_t=1$ and $p_t$ when both indicators are one; $t+1$ denotes the updated sets.
Artifact acceptance does not automatically promote its Profile. Packages retain hashes, model references, checks and validation scores. The controller returns the validation-best accepted artifact, breaking ties by canonical ID, or no submission. Figure~\ref{fig:role-prompts} summarizes the controller interfaces. Appendix~\ref{app:algorithms} gives the execution procedure. The \href{https://github.com/CORVA-GPR/CORVA}{repository} provides a reference implementation of the controller and task evaluators.

\noindent\textbf{Evaluation Settings.}
Offline native scoring evaluates sealed validation-selected incumbents and the final return without affecting selection. Valid requires the fixed delivery checks; Qualified also requires a complete native test score meeting the task threshold. Native summaries use scoreable Valid finals; Ever-Valid records internal acceptance. FVB/FQB measure the fraction of the $128$k generated-token cap spent at first acceptance/first qualifying validation-selected incumbent, assigning $100\%$ when absent. Core summaries average four tasks within each of five seed blocks; SD uses the $n-1$ denominator, where $n=5$ is the number of seed-block means. Paired bootstrap resamples these blocks 10,000 times with PCG64 seed 20261001 and linear 2.5/97.5 percentiles.

Paired binary and native-score comparisons use exact McNemar and Wilcoxon tests, respectively.

\FloatBarrier

\section{More Experimental Results}
\label{app:results}\label{app:evaluation-details}\label{app:additional-author-data}
In this section, we present additional experimental comparisons of CORVA and the baselines. Two-pass denotes the Two-pass Joint baseline. Appendix~\ref{app:eval-statistics} defines the metrics. The following sections report delivery, native quality, mechanism tests and resource use.

\subsection{How Reliably Does CORVA Deliver Qualified Results?}\label{app:rq1}

\begin{figure}[!htbp]
\centering
\includegraphics[width=\textwidth]{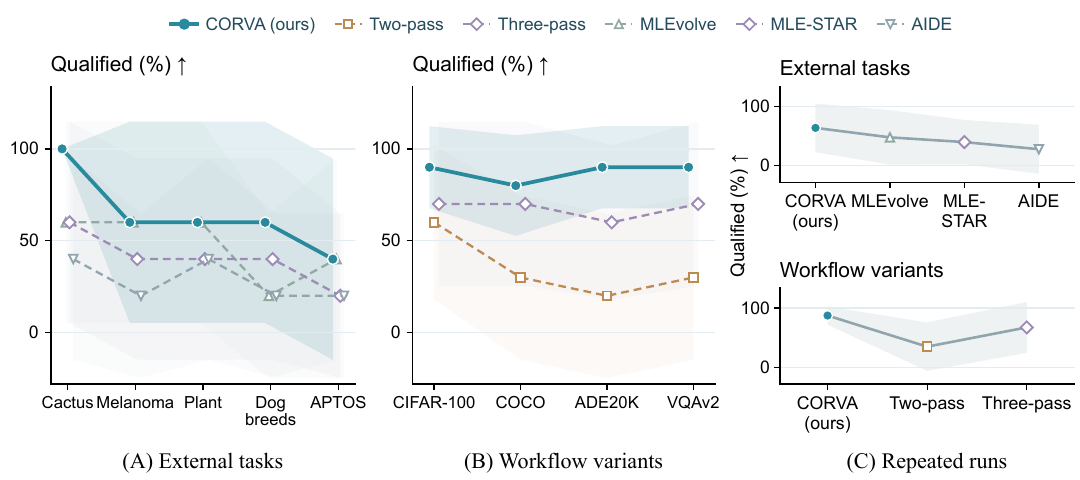}
\caption{Qualified delivery across tasks and repeated runs. Points and bands show mean $\pm$ SD across five seeds. (A) Five external visual tasks, with one launch per task and seed. (B) Four core tasks, each with two workflow configurations: RandAugment/distilled initialization (CIFAR-100), multiscale training/pseudo-label initialization (COCO), boundary loss/multiscale feature fusion (ADE20K), and vocabulary extension/CLIP fusion (VQAv2). The two configurations are averaged within each seed before computing mean and SD. (C) Seed-block Qualified rates: each seed averages five external tasks (top) or eight workflow variants (bottom). Lines guide categorical comparisons; the suites are summarized separately.}\label{fig:delivery-runs}
\end{figure}

In this section, we examine Qualified delivery across external visual tasks, workflow variants and repeated seeds (Figure~\ref{fig:delivery-runs}). Table~\ref{tab:additional-native-quality} complements the delivery rates with external-task and core validation scores.

\noindent\textbf{Final validity and event logs.} Table~\ref{tab:headline} uses the original launch records for paired comparisons. A subsequent audit of validation outputs identified 17 additional valid finals. The counts rose from 17/20 to 20/20 for CORVA, from 14/20 to 20/20 for Two-pass and from 9/20 to 17/20 for Repair-first. With these updates, both CORVA and Two-pass have 100\% final validity (paired McNemar $p=1$). Some newly verified outputs lack a matching acceptance event in the logs. We keep the original Ever-Valid and timing series separate from the updated counts. The audit supplies no new held-out scores and leaves Qualified unchanged.
\contribnum{1}~\textbf{External tasks.} MLE-STAR is independently reimplemented; the other baselines use adapted forks. CORVA qualifies all five Cactus runs and three of five Dog Breed runs, giving it the highest rate on both tasks. It ties MLEvolve on Melanoma, Plant and APTOS, leading or matching the strongest baseline on all five tasks (Figure~\ref{fig:delivery-runs}(A)).
\contribnum{2}~\textbf{Workflow configurations.} Across two workflow configurations and five seeds per task, CORVA qualifies eight or nine of ten runs under the same 128k-token and 500-call caps, compared with two to six for Two-pass and six to seven for Three-pass. CORVA leads Three-pass by 10--30~pp across all four tasks (Figure~\ref{fig:delivery-runs}(B)).
\contribnum{3}~\textbf{Repeated runs.} External-task delivery varies substantially across seeds for every method, with CORVA achieving the highest mean Qualified rate. CORVA achieves higher Qualified delivery across external tasks and workflow variants, with lower between-seed SD and more consistent performance in the workflow experiments (Figure~\ref{fig:delivery-runs}(C)).

\begin{table}[!htbp]
\centering\small
\caption{Native quality of scoreable final outputs. Entries are mean $\pm$ SD. Bold/underline mark the best/second-best means. External scores and core validation scores use separate cohorts; validation scores are not the held-out scores used to determine Qualified.}
\label{tab:additional-native-quality}
\normalfont\color{black}\small
\setlength{\tabcolsep}{3pt}\renewcommand{\arraystretch}{0.97}
\setlength{\aboverulesep}{0.8pt}\setlength{\belowrulesep}{1.0pt}
\colorlet{corvatablefill}{routeblue!9}
\begin{tabularx}{\textwidth}{@{}lCCC>{\columncolor{corvatablefill}}C@{}}
\toprule
\multicolumn{5}{@{}l}{\textbf{External tasks}}\\
Task / metric & MLEvolve~\cite{mlevolve} & MLE-STAR~\cite{mlestar} & AIDE~\cite{aide} & CORVA (ours) \\
\midrule
Cactus / AUC $\uparrow$ & $\underline{0.9060}\pm0.0160$ & $0.9002\pm0.0166$ & $0.8920\pm0.0190$ & $\mathbf{0.9238}\pm0.0060$ \\
Melanoma / AUC $\uparrow$ & $\mathbf{0.8070}\pm0.0138$ & $0.7980\pm0.0201$ & $0.7945\pm0.0177$ & $\underline{0.8060}\pm0.0159$ \\
Plant / mean AUC $\uparrow$ & $\mathbf{0.8575}\pm0.0119$ & $0.8445\pm0.0171$ & $0.8440\pm0.0234$ & $\underline{0.8540}\pm0.0155$ \\
Dog breeds / log loss $\downarrow$ & $1.4785\pm0.0544$ & $\underline{1.4510}\pm0.0715$ & $1.5020\pm0.1160$ & $\mathbf{1.3973}\pm0.0718$ \\
APTOS / weighted $\kappa$ $\uparrow$ & $\underline{0.7500}\pm0.0189$ & $0.7455\pm0.0233$ & $0.7370\pm0.0297$ & $\mathbf{0.7513}\pm0.0271$ \\
\bottomrule\end{tabularx}
\par\vspace{2pt}\begin{tabularx}{\textwidth}{@{}lCCCC@{}}
\toprule\multicolumn{5}{@{}l}{\textbf{Core validation}}\\
Controller & CIFAR-100 Top-1 (\%) & VQAv2 accuracy (\%) & ADE20K (mIoU) & COCO (box mAP) \\
\midrule
Two-pass & $79.57\pm0.66$ & $58.36\pm0.60$ & $38.59\pm0.79$ & $33.15\pm0.59$ \\
One-pass & $78.88\pm0.72$ & $59.89\pm0.78$ & $38.48\pm0.53$ & $33.24\pm0.49$ \\
Three-pass & $\underline{81.10}\pm0.47$ & $\mathbf{61.59}\pm0.52$ & $\mathbf{40.39}\pm0.36$ & $\mathbf{35.36}\pm0.39$ \\
ReWOO~\cite{rewoo} & $80.48\pm0.42$ & $60.98\pm0.37$ & $39.64\pm0.34$ & $34.60\pm0.17$ \\
LATS~\cite{lats} & $80.88\pm0.44$ & $\underline{61.21}\pm0.45$ & $\underline{40.10}\pm0.35$ & $\underline{34.84}\pm0.36$ \\
Repair-first & $79.41\pm0.56$ & $59.51\pm0.59$ & $39.00\pm0.34$ & $33.47\pm0.59$ \\
\rowcolor{corvatablefill} CORVA (ours) & $\mathbf{81.45}\pm0.56$ & $60.52\pm0.60$ & $39.08\pm0.77$ & $33.77\pm0.64$ \\
\bottomrule
\end{tabularx}
\par\vspace{2pt}\noindent\begin{minipage}{\textwidth}\footnotesize
One-pass, Two-pass, Three-pass, and Repair-first are control baselines defined in this study.
\end{minipage}
\end{table}

\subsection{Which Components Improve Delivery?}\label{app:rq2}

\begin{figure}[!htbp]
\centering
\includegraphics[width=\textwidth]{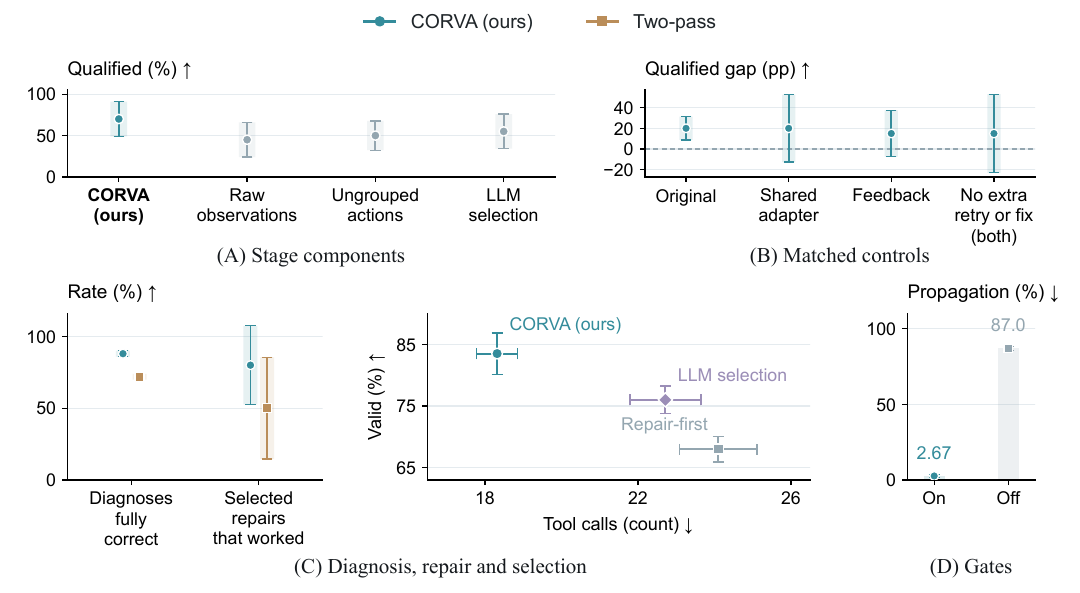}
\caption{Components that improve delivery (mean $\pm$ SD; five repeats/seed blocks). (A) Stage controls; ungrouped actions omit contract-conditioned instructions. (B) Paired CORVA (ours)--Two-pass Qualified gaps; four tasks/seed in (A,B). (C) Separate diagnosis (50 states/repeat), repair-trajectory and fixed-candidate selection (40 states/repeat) tests. Selection shows Valid versus tool calls, both with SD. (D) Injected-defect propagation (60 cases/condition/seed); basic checks remain enabled.}\label{fig:components}
\end{figure}

\begin{figure}[!htbp]\centering
\begin{subfigure}[t]{.24\textwidth}\centering
\includegraphics[width=\linewidth]{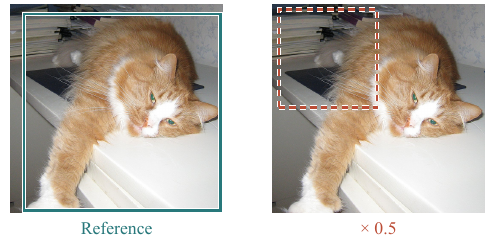}
\caption{COCO: cat frame}\label{fig:executed-checks:a}
\end{subfigure}\hfill
\begin{subfigure}[t]{.24\textwidth}\centering
\includegraphics[width=\linewidth]{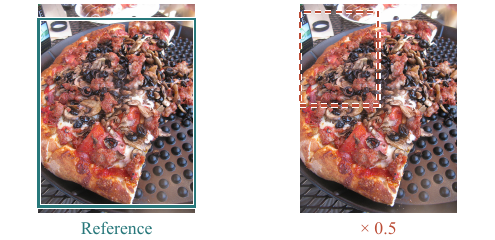}
\caption{COCO: pizza frame}\label{fig:executed-checks:b}
\end{subfigure}\hfill
\begin{subfigure}[t]{.24\textwidth}\centering
\includegraphics[width=\linewidth]{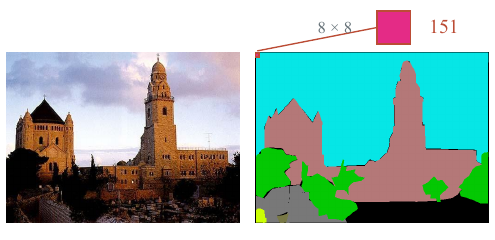}
\caption{ADE: class ID}\label{fig:executed-checks:c}
\end{subfigure}\hfill
\begin{subfigure}[t]{.24\textwidth}\centering
\includegraphics[width=\linewidth]{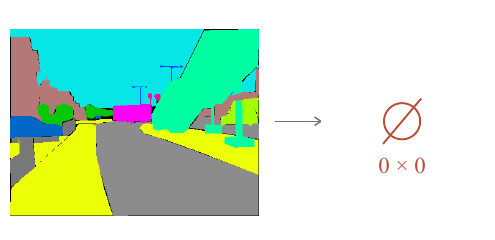}
\caption{ADE: empty array}\label{fig:executed-checks:d}
\end{subfigure}\par\smallskip
\begin{subfigure}[t]{.24\textwidth}\centering
\includegraphics[width=\linewidth]{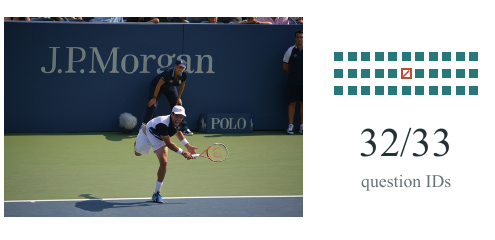}
\caption{VQA: missing ID}\label{fig:executed-checks:e}
\end{subfigure}\hfill
\begin{subfigure}[t]{.24\textwidth}\centering
\includegraphics[width=\linewidth]{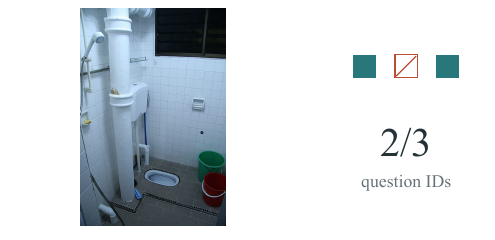}
\caption{VQA: missing ID}\label{fig:executed-checks:f}
\end{subfigure}\hfill
\begin{subfigure}[t]{.24\textwidth}\centering
\includegraphics[width=\linewidth]{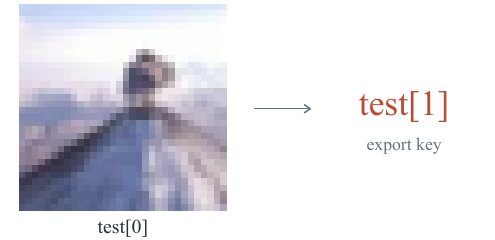}
\caption{CIFAR: wrong key}\label{fig:executed-checks:g}
\end{subfigure}\hfill
\begin{subfigure}[t]{.24\textwidth}\centering
\includegraphics[width=\linewidth]{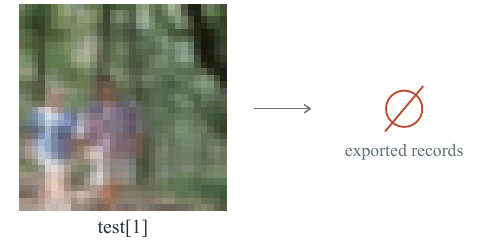}
\caption{CIFAR: missing key}\label{fig:executed-checks:h}
\end{subfigure}
\caption{Eight delivery checks. Solid/dashed COCO boxes show reference/half-scale exports. ADE exports contain class 151 or no elements; VQA exports omit a question ID; CIFAR exports misbind or omit a row key. Panels (A--H) use COCO images 58111/127476, ADE validation images 00000002/00000003, VQA question IDs 885016/6818001 and CIFAR test rows 0/1, respectively.}\label{fig:executed-checks}\end{figure}

In this section, we examine stage components, matched interventions, diagnosis, repair and gates (Figure~\ref{fig:components}). Figure~\ref{fig:executed-checks} illustrates eight delivery checks covering coordinate frames, mask validity, question IDs and output keys. Controller arms share workers, observations, schemas, permissions and caps; branches and replanning count toward these caps.
\contribnum{1}~\textbf{Structured stages raise mean Qualified.} CORVA averages 70\% Qualified. Raw observations in place of Evidence compilation reduce this to 45\%; ungrouped actions in place of contract-conditioned construction give 50\%. Replacing deterministic ranking with LLM selection gives 55\% (Figure~\ref{fig:components}(A)).
\contribnum{2}~\textbf{Higher mean Qualified under matched interventions.} The mean CORVA--Two-pass Qualified gap is 20~pp in the original comparison and with a shared export adapter. It is 15~pp when Two-pass receives structured feedback or both controllers lose their extra retry/correction eligibility (Figure~\ref{fig:components}(B)). Ordinary eligible repairs remain available in the latter comparison. Each arm contains 20 launches. With tickets disabled, CORVA and Two-pass return 11/20 and 8/20 Qualified finals and 14/20 and 15/20 Valid finals, respectively.
\contribnum{3}~\textbf{Higher mean diagnosis accuracy and repair success, with more efficient selection.} Three separate tests compare these outcomes (Figure~\ref{fig:components}(C)). Diagnosis must identify the correct failed check, fault level and location without false attribution; mean accuracy is 88\% for CORVA versus 72\% for Two-pass. Selected repairs resolve their target faults at mean rates of 80\% versus 50\% on the controllers' separate trajectories. With Evidence, candidates, memory, permissions and remaining budget fixed, deterministic ranking achieves 83.5\% post-action Valid, versus 76\% for LLM selection and 68\% for Repair-first, with fewer tool calls. In a separate first-blocker cohort, the next selected repair resolves the fault in 4/5 CORVA cases and 2/6 Two-pass cases.
\contribnum{4}~\textbf{Gates limit injected-defect propagation.} Mean propagation is 2.67\% with gates enabled versus 87\% with gates disabled (Figure~\ref{fig:components}(D)). Propagation counts injected defects that remain in the returned artifact and violate its contract; both conditions retain basic file, shape and type checks. Additional independent audits compare CORVA with Two-pass on candidate admission, artifact acceptance and Profile promotion (172, 128 and 140 objects per arm). For candidate admission, CORVA's error rate is $4.07\pm1.58$\%, compared with $11.04\pm2.38$\% for Two-pass. At artifact acceptance, the rates are $3.88\pm2.72$\% for CORVA and $8.55\pm4.16$\% for Two-pass. For Profile promotion, CORVA has $4.29\pm1.60$\% error, compared with $10.71\pm4.37$\% for Two-pass.

\subsection{How Do Experience and Retrieval Affect Delivery?}\label{app:rq3}\label{app:eval-memory}

\begin{figure}[!htbp]
\centering
\includegraphics[width=\textwidth]{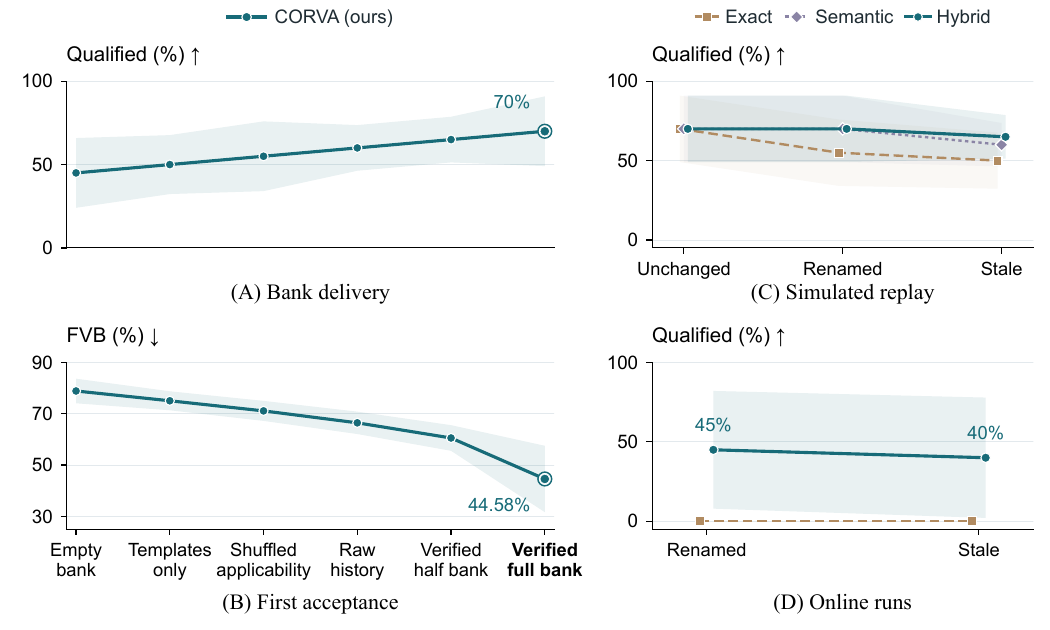}
\caption{Experience and retrieval. (A) Qualified delivery and (B) first-acceptance budget share across six bank settings. Qualified under drift in (C) simulated replay and (D) independent online runs. Points and bands show mean $\pm$ SD across five seeds, each averaging four tasks. Lines guide categorical comparisons; small offsets reveal ties. FVB is the generated-budget share at first acceptance, with 100\% for no event. Full-bank and unchanged-Exact results reuse core runs. Banks reset per launch and exclude target tests.}\label{fig:bank-retrieval}
\end{figure}

In this section, we examine how experience and retrieval affect delivery (Figure~\ref{fig:bank-retrieval}). The full verified bank yields higher mean Qualified rates and lower mean FVB in the bank controls; Hybrid yields higher mean Qualified rates than Exact under the tested drift conditions. We compare three retrieval rules on the same compatible pool. Exact matches stored keys, Semantic uses embedding similarity, and Hybrid keeps exact matches before adding nonduplicate semantic matches. Unchanged retains the original records, Renamed changes identifiers only, and Stale uses a bank containing outdated records. Evidence and Action each receive at most 4k retrieved tokens.
\contribnum{1}~\textbf{Verified experience improves delivery.} The experience bank contains 145 executed Profiles from twelve development sources: 32 preprocessing, 47 training/fine-tuning, 38 export/conversion and 28 repair Profiles. It excludes ready-made submissions and images shared with target COCO/VQA tasks. Qualified rises from 45\% with an empty bank to 70\% with the full verified bank (Figure~\ref{fig:bank-retrieval}(A)). Context controls fix the initial Profiles and Budget statistics: no context, top-4 and top-8 give 60\%, 65\% and 70\% Qualified, with a paired top-8 gain of $10.00\pm13.69$ pp over no context.
\contribnum{2}~\textbf{Verified experience lowers FVB.} FVB falls from $66.47\pm4.36\%$ with raw history to $44.58\pm12.94\%$ with the full verified bank (Figure~\ref{fig:bank-retrieval}(B)). The paired difference is $-21.89\pm10.59$ pp.
\contribnum{3}~\textbf{Hybrid exceeds Exact under drift in replay.} Renaming changes identifiers only. Under renaming, Hybrid and Semantic both reach 70\% Qualified, compared with 55\% for Exact. With stale records, Hybrid reaches 65\%, followed by Semantic at 60\% and Exact at 50\% (Figure~\ref{fig:bank-retrieval}(C)). Table~\ref{tab:retrieval-diagnostics} reports the complementary replay diagnostics; FQB retains the 100\% no-event penalty.
\contribnum{4}~\textbf{Online delivery favors Hybrid.} In the separate online cohort, the stale bank contains 30\% outdated Profiles. Hybrid qualifies 9/20 renamed and 8/20 stale runs, versus 0/20 for Exact in each condition (Figure~\ref{fig:bank-retrieval}(D)).

\begin{table}[!htbp]
\centering\small
\caption{Simulated-replay retrieval diagnostics (mean $\pm$ SD over five seeds; \%). Coverage is the fraction of 145 bank Profiles returned at least once per seed; stale selections are the fraction of selected entries that are outdated.}
\label{tab:retrieval-diagnostics}
\normalfont\color{black}\small
\setlength{\tabcolsep}{3pt}\renewcommand{\arraystretch}{0.97}
\setlength{\aboverulesep}{0.8pt}\setlength{\belowrulesep}{1.0pt}
\colorlet{corvatablefill}{routeblue!9}
\begin{tabularx}{\columnwidth}{@{}lCCC@{}}
\toprule
Retrieval & Coverage $\uparrow$ & Stale $\downarrow$ & FQB $\downarrow$ \\
\midrule\multicolumn{4}{@{}l}{\textbf{Unchanged}}\\
Exact & $71.45\pm4.21$ & $\mathbf{3.09}\pm0.48$ & $\underline{51.43}\pm11.99$ \\
Semantic & $\underline{80.41}\pm4.21$ & $5.69\pm0.44$ & $52.08\pm9.90$ \\
\rowcolor{corvatablefill} Hybrid & $\mathbf{83.17}\pm4.21$ & $\underline{4.92}\pm0.46$ & $\mathbf{51.20}\pm9.60$ \\
\midrule\multicolumn{4}{@{}l}{\textbf{Renamed}}\\
Exact & $40.00\pm4.05$ & $\mathbf{2.76}\pm0.58$ & $70.14\pm13.88$ \\
Semantic & $\underline{78.34}\pm4.21$ & $6.21\pm0.41$ & $\underline{53.78}\pm10.03$ \\
\rowcolor{corvatablefill} Hybrid & $\mathbf{81.79}\pm4.21$ & $\underline{5.30}\pm0.41$ & $\mathbf{52.86}\pm10.00$ \\
\midrule\multicolumn{4}{@{}l}{\textbf{Stale}}\\
Exact & $70.07\pm4.21$ & $19.37\pm0.45$ & $76.42\pm13.00$ \\
Semantic & $\underline{78.34}\pm4.21$ & $\underline{15.95}\pm0.49$ & $\underline{64.88}\pm12.19$ \\
\rowcolor{corvatablefill} Hybrid & $\mathbf{81.10}\pm4.21$ & $\mathbf{14.44}\pm0.52$ & $\mathbf{58.34}\pm14.09$ \\
\bottomrule
\end{tabularx}
\end{table}

\subsection{Can CORVA Deliver More with Less?}\label{app:rq4}\label{app:a28}

In this section, we compare online resource use and Qualified delivery under matched budget limits on the evaluated tasks.
\contribnum{1}~\textbf{Lower mean online resource use.} Each resource estimate averages four tasks within each of five seeds. Input includes context, cached input and tool returns; controller output includes branches and replans but excludes Worker generation. Online time covers initialization, execution, checks and recovery through the final return. Compared with Two-pass, CORVA uses $2.25\pm1.45$k fewer input tokens, $0.64\pm0.18$k fewer controller-output tokens, $0.47\pm0.17$ fewer GPU hours and $1.11\pm0.16$ fewer wall hours (paired mean $\pm$ SD; Figure~\ref{fig:resource_tradeoffs}(B)).
\contribnum{2}~\textbf{Higher delivery rates under generation limits.} Both controllers use the same Worker. From 64k to 256k generated tokens, Two-pass Qualified rises from $25\%$ to $60\%$, while CORVA remains higher, rising from $45\%$ to $75\%$ (Figure~\ref{fig:resource_tradeoffs}(A)).
\begin{figure}[!htbp]
\centering
\includegraphics[width=\textwidth]{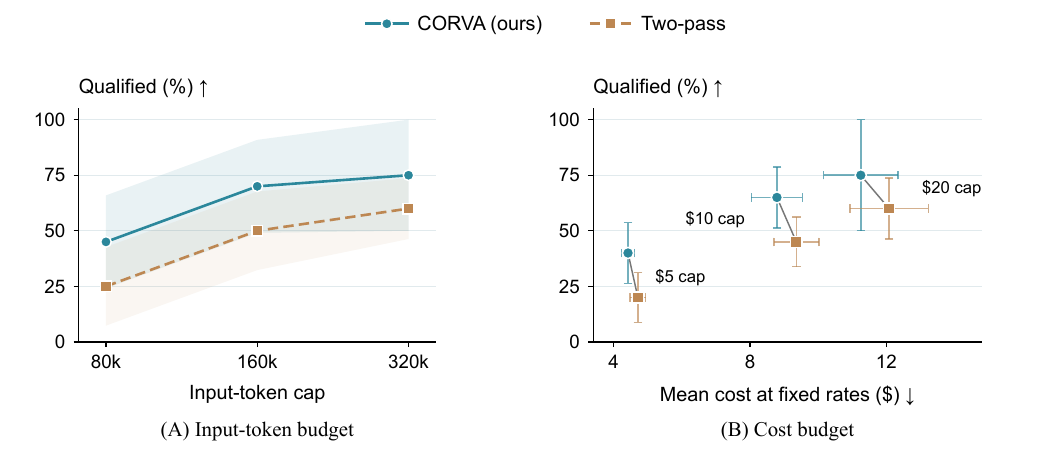}
\caption{Delivery under additional budget limits. (A) Qualified under cumulative input-token caps. (B) Qualified versus mean cost; connectors match methods at the labeled caps. Points show means; bands and horizontal/vertical whiskers show marginal SD across five four-task seed blocks (20 launches per method/cap). Sweeps use separate cohorts; costs are calculated from token usage recorded during execution at the fixed rates in Appendix~\ref{app:rq4}.}\label{fig:budget-sweeps}
\end{figure}
\contribnum{3}~\textbf{Higher delivery rates under input limits.} Input and cost sweeps retain the 128k generated-token, 500-call and 48-hour limits. Calls reserve prompt tokens and the maximum permitted response before dispatch, including retries. CORVA has higher mean Qualified at 80k, 160k and 320k input-token caps (Figure~\ref{fig:budget-sweeps}(A)). In each of the three separately analyzed budget sweeps, paired Qualified gains are $20.00\pm11.18$ pp at the low and middle caps and $15.00\pm13.69$ pp at the high cap. At the 80k cap, CORVA uses $72.40\pm3.26$k input tokens, compared with $76.52\pm2.82$k for Two-pass. With a 160k cap, input use rises to $128.30\pm5.86$k for CORVA and $135.70\pm5.54$k for Two-pass. At 320k, CORVA uses $141.60\pm6.98$k, while Two-pass uses $150.20\pm6.39$k.
\contribnum{4}~\textbf{More qualified deliveries at lower cost.} We calculate cost from recorded token usage at fixed rates of \$0.01 per 1k input tokens, \$0.03 per 1k output tokens and \$0.0001 per 1k embedding tokens. Cached input counts toward the input cap but incurs no cost under this accounting. At the \$10 cap, CORVA reaches $65\%$ Qualified at a mean cost of \$8.79, compared with $45\%$ and \$9.36 for Two-pass. This is a 20 pp gain in mean Qualified with 6.1\% lower mean cost. At the \$5 cap, the gain is also 20 pp, with mean cost 6.2\% lower than Two-pass. At the \$20 cap, CORVA has 15 pp higher mean Qualified and 6.9\% lower mean cost (Figure~\ref{fig:budget-sweeps}(B)).

\FloatBarrier

\section{Algorithms}
\label{app:algorithms}\label{app:method-runtime}\label{app:method-controller-procedures}
\label{app:algorithm-evidence}\label{app:algorithm-action}\label{app:method-selection}
\label{alg:route}\label{alg:corva-overall}
In this section, we give the CORVA execution loop. Evidence and Action each make at most one model call per round; Budget is deterministic. State and interfaces follow Section~\ref{sec:method} and Appendix~\ref{app:method-accounting}. At round $t$, $w_t$ is the workspace, $\mathbf b_t$ the remaining tool-call/generated-token budget, $\mathcal M_t$ the episode bank, $\mathcal P_t$ the Profile library, $\mathcal R_t$ the accepted-artifact set, and $h_t$ the attempt and recovery ledger. Subscript $0$ denotes initialization.

\begingroup
\setlength{\intextsep}{6pt}
\begin{algorithm}[!htbp]
\begin{minipage}{\columnwidth}
\begingroup
\hrule height 0.8pt\kern2pt
\captionsetup{type=algorithm,name=Algorithm,labelfont=bf,justification=raggedright,singlelinecheck=false,hypcap=false,labelsep=space,skip=2pt}
\caption{CORVA: Contract-Orchestrated Visual Agents}
\label{alg:corva-evidence}\label{alg:corva-action}\label{alg:corva-budget}
\hrule height 0.4pt\kern2pt
\small\raggedright\fontsize{9}{10.25}\selectfont
\setlength{\algorithmicindent}{1.2em}
\begin{algorithmic}[1]
\REQUIRE Manifest; verified $(w_0,\mathbf b_0,\mathcal M_0,\mathcal P_0,h_0)$
\ENSURE Validation-best accepted artifact, or no submission
\STATE $\mathcal R_0\gets\varnothing$; $K_{\rm prev}\gets\bot$
\FOR{each affordable round $t$ within manifest limits}
\STATE Initialize $L_t=O_t=0$, $\mathbf c_t^{\rm exec}=\mathbf0$, $w_{t+1}=w_t$
\STATE $(E_t,\mathbf c_t^{\rm ev})\gets\textbf{\textsc{Evidence}}(w_t,\mathcal M_t;\mathbf b_t)$
\STATE If $\SchemaOK(E_t)$, call $\textbf{\textsc{Action}}$ with $E_t,\mathcal M_t,\mathcal P_t$ and balance $\mathbf b_t-\mathbf c_t^{\rm ev}$ to obtain $(\mathcal A_t,\mathbf c_t^{\rm act})$; otherwise set $(\mathcal A_t,\mathbf c_t^{\rm act})=(\bot,\mathbf0)$
\STATE $\mathbf b'_t\gets\mathbf b_t-\mathbf c_t^{\rm ev}-\mathbf c_t^{\rm act}$; set $(d_t,a_t,e_t)$ to the \textbf{\textsc{Budget}} output if both role outputs pass validation, otherwise to $(\Stop,\bot,\mathrm{none})$
\IF{$a_t\ne\bot$}
\STATE Writer reserves $(a_t,e_t)$ once; $p_t\gets\operatorname{Profile}(a_t)$; $\mathbf q_t\gets\mathbf q(p_t)$; $\boldsymbol\ell_t\gets\min\{\mathbf a(p_t),\mathbf b'_t\}-\mathbf q_t$
\STATE $\begin{aligned}[t]&(w_{t+1},y_t,s_t,\mathbf c_t^{\rm exec})\gets\\[-1pt]&\quad\operatorname{ExecuteAndCheck}(p_t,w_t;\boldsymbol\ell_t,\mathbf q_t)\end{aligned}$
\STATE $L_t\gets W_t(y_t)\land\PathOK(y_t)\land\SubmitOK(y_t)$; $O_t\gets\OutOK(s_t,p_t,w_{t+1})$; $K_{\rm prev}\gets K(a_t)$
\ENDIF
\STATE Writer commits costs and sets by Eqs.~\eqref{eq:budget}, \eqref{eq:admission}, records the episode and ledger as $(\mathcal M_{t+1},h_{t+1})$, all exactly once
\STATE \textbf{if} $d_t=\Stop$ or a terminal limit is reached \textbf{then break}
\ENDFOR
\STATE \textbf{return} validation-best accepted artifact, or none
\end{algorithmic}

\par\smallskip\hrule height 0.4pt
\endgroup
\end{minipage}
\end{algorithm}
\endgroup

Here $E_t$ is the Evidence object and $\mathcal A_t$ the candidate array. Budget returns the decision $d_t$, selected candidate $a_t$ and eligibility route $e_t$ (empirical, probe, retry, correction or none). The operator $\operatorname{Profile}(a_t)$ returns its Profile $p_t$; $K_{\rm prev}$ stores the last executed candidate's key. The vector $\mathbf q_t$ reserves checking resources, and $\boldsymbol\ell_t$ is the allowance left for execution and restoration. $W_t(y_t)$ is true exactly when artifact version $y_t$ was produced by the current round's execution. The symbols $\bot$, $\varnothing$, $\gets$ and $\land$ denote an absent/invalid object, an empty set, assignment and logical conjunction. \SchemaOK{} checks the Evidence schema, typed sources and registered derivations.

Writer consumes probes/tickets at dispatch and releases unused allowance after settlement; failed work remains charged. Missing receipts suspend calls; unrecoverable receipts terminate execution with audit-incomplete status. Return uses canonical-ID tie breaking and a package-integrity check.

Evidence meters versioned observations and checker/validation records, then retrieves all compatible field/gap matches in episode-ID order. Compatibility fixes task-contract, schema, executor and permission versions. After input and context checks, one generation produces $E=(\Omega,\mathcal G,\mathbf b,\Pi)$, where $\Omega$ records artifact and validation state, $\mathcal G$ contains delivery and quality gaps, $\mathbf b$ is the remaining budget, and $\Pi$ contains source references. Validation checks typed sources, registered derivations, unavailable/null fields and gap references. It returns $E$ or a typed failure with reasons and incurred cost.

Action uses $E$ and compatible Profiles/history to propose at most one candidate per target group, respecting prerequisites. Existing entries remain unchanged unless corrected; new Profiles remain provisional. After input and context checks, one generation produces the candidate array. Validation checks required inputs, six Profile fields, permissions, predicates, $K(a),H(a)$, recovery references/metadata, canonical IDs and signature uniqueness. Here $a$ is a candidate, $K(a)$ its target-group/functional-signature key, and $H(a)$ its runtime-computed entry-revision hash. The array is either accepted in full, including when empty, or rejected with reasons and incurred cost; invalid entries are never silently removed.

Budget does not call a model. It deduplicates executions matched by key, revision, metric, partition and executor, then applies Eq.~\eqref{eq:assessments} or unmeasured defaults. Valid inputs, permissions and contracts, a finite checking reserve $\mathbf q(p)\preceq\min\{\mathbf a(p),\mathbf b'\}$, and estimated total cost $\widehat{\mathbf c}(a)\preceq\mathbf b'$ are required. Here $p$ is candidate $a$'s Profile, $\mathbf a(p)$ its stage allowance, $\mathbf q(p)$ its checking reserve, $\mathbf b'$ the post-controller balance, and $\widehat{\mathbf c}(a)$ its estimated execution/restoration/checking cost. Vector comparison $\preceq$ and $\min$ apply componentwise in tool-call/generated-token units; bold $\mathbf a(p)$ is an allowance, not a candidate. Here $n_a$ counts compatible same-revision executions and $\widehat r$ is their failure rate. Eligibility follows this order: positive empirical utility with $n_a>0$ and $\widehat r<1$; an unused cold probe; unresolved-delivery recovery with an unspent shared ticket (retry before correction). Delivery gaps/prerequisites take tier zero; other actions take tier one. Cold/corrective probes have zero utility; retries retain revision estimates. Equation~\eqref{eq:selection} selects one eligible candidate: \Keep{} for the previous key, otherwise \Reroll{}; an empty set yields \Stop{}. The Decision Card retains all assessments, contributing IDs, exclusions and selected eligibility. Recovery conditions are specified in Appendix~\ref{app:method-accounting}.

\end{document}